\documentclass{article}

\usepackage[main, final]{neurips_2026}

\usepackage[utf8]{inputenc} 
\usepackage[T1]{fontenc}    
\usepackage{hyperref}       
\usepackage{url}            
\usepackage{booktabs}       
\usepackage{amsfonts}       
\usepackage{nicefrac}       
\usepackage{microtype}      
\usepackage{xcolor}         
\usepackage{multirow}
\usepackage{booktabs}
\usepackage{graphicx}
\usepackage{wrapfig}
\usepackage{enumitem}
\usepackage{subcaption} 
\usepackage{caption}
\usepackage{etoc} 
\usepackage{changepage}
\usepackage{amsmath}
\usepackage{algorithm}
\usepackage{algorithmic}

\title{Beyond Feature Disruption: Boundary-Diverting Unlearnable Examples against Linear Probing}

\author{Zhihao Li$^{1}$\quad Jiale Cai$^{1}$ \quad Gezheng Xu$^{1,}$\thanks{Corresponding author} \quad Ruiyi Fang$^{1}$ \quad Hao Zheng$^{2}$ \\\textbf{Ruizhi Pu}$^{3}$ \quad \textbf{Zhong Ji}$^{4}$ \quad \textbf{Charles Ling}$^{1}$ \quad \textbf{Boyu Wang}$^{1,5}$ \vspace{0.3em}\\
$^{1}$ Western University \quad 
$^{2}$ Shenzhen Campus of Sun Yat-sen University\quad\\
$^{3}$ Southeast University 
$^{4}$ Tianjin University
$^{5}$ Vector Institute\\
\texttt{\{zli3446,jcai336,gxu86,rfang32,charles.ling\}@uwo.ca}  \\
\texttt{zhengh239@mail.sysu.edu.cn} \quad \texttt{ruizhipu@seu.edu.cn}\quad \texttt{jizhong@tju.edu.cn}\\
\texttt{ bwang@csd.uwo.ca}
}

\begin{document}

\setcounter{footnote}{1}   
\maketitle
\setcounter{footnote}{0}

\begin{abstract}
Unlearnable Examples (UEs) have emerged as a promising data protection strategy against unauthorized model training, which adds imperceptible perturbations into data to degrade generalization. Existing studies predominantly assume a fully trainable target model, where unlearnability is achieved by disrupting clean feature representations. However, this assumption grows increasingly unrealistic with the prevalence of pretrained models, where unauthorized users can freeze the backbone and perform linear probing, preserving discriminative representations and thereby invalidating the core mechanism of previous UEs. In this paper, we investigate this practical yet challenging linear probing setting and reveal a fundamental vulnerability. To address this, we propose \textbf{DIVERT} (\textbf{D}ecision-boundary d\textbf{I}version \textbf{V}ia s\textbf{E}mantic-decoupled o\textbf{R}thogonal \textbf{T}argets), a novel framework that shifts the design principle from feature disruption to explicit decision boundary diversion. Our intuition is that projecting perturbed samples into a subspace orthogonal to the semantic manifold induces spurious linear separability, thereby steering the decision boundary away from original prototypes. Building on this principle, DIVERT first constructs synthetic class anchors within the semantic-decoupled subspace, then employs a cross-attention mechanism to jointly optimize these anchors while pushing perturbed samples toward them to establish spurious separability. Subsequently, it incorporates a surrogate linear head to simulate the linear probing procedure, further refining perturbations to actively divert the decision boundary. Extensive experiments demonstrate that DIVERT establishes effective unlearnability across diverse datasets and backbones. Code is available at \url{https://github.com/zhli-cs/DIVERT}.
\end{abstract}

\section{Introduction}
The rise of the internet has advanced the construction of large-scale datasets~\citep{deng2009imagenet}, greatly accelerating the development of Deep Neural Networks (DNNs) and data-centric deep learning~\citep{lecun2015deep,zheng2023multifeature,zhou2025video,fang2026saga,zhang2026interleaved}. However, growing concerns are arising regarding unauthorized data usage. To safeguard data privacy, Unlearnable Examples (UEs)~\citep{EMN,sandoval2023can,zhu2024toward,li2025detecting,liu2026perturbationinduced} have emerged as a promising data protection strategy. By adding imperceptible perturbations to training data, UEs mislead models into learning spurious correlations rather than meaningful semantics, thereby substantially reducing clean test performance.

Existing studies predominantly focus on generating UEs to trick a fully trainable target model. However, with the growing prevalence of pretrained models, practitioners increasingly leverage pretrained backbones and perform only linear probing~\citep{alain2016understanding, he2020momentum, CLIP}. This paradigm maintains satisfactory performance and avoids heavy finetuning on downstream datasets, exhibiting great potential in practical scenarios. However, the efficacy of UEs under this scenario has not been investigated, leaving a critical gap in examining their effectiveness in real-world deployment.

\begin{figure*}[t!]
    \centering
    \begin{subfigure}[b]{0.27\linewidth}
        \centering
        \includegraphics[width=\linewidth]{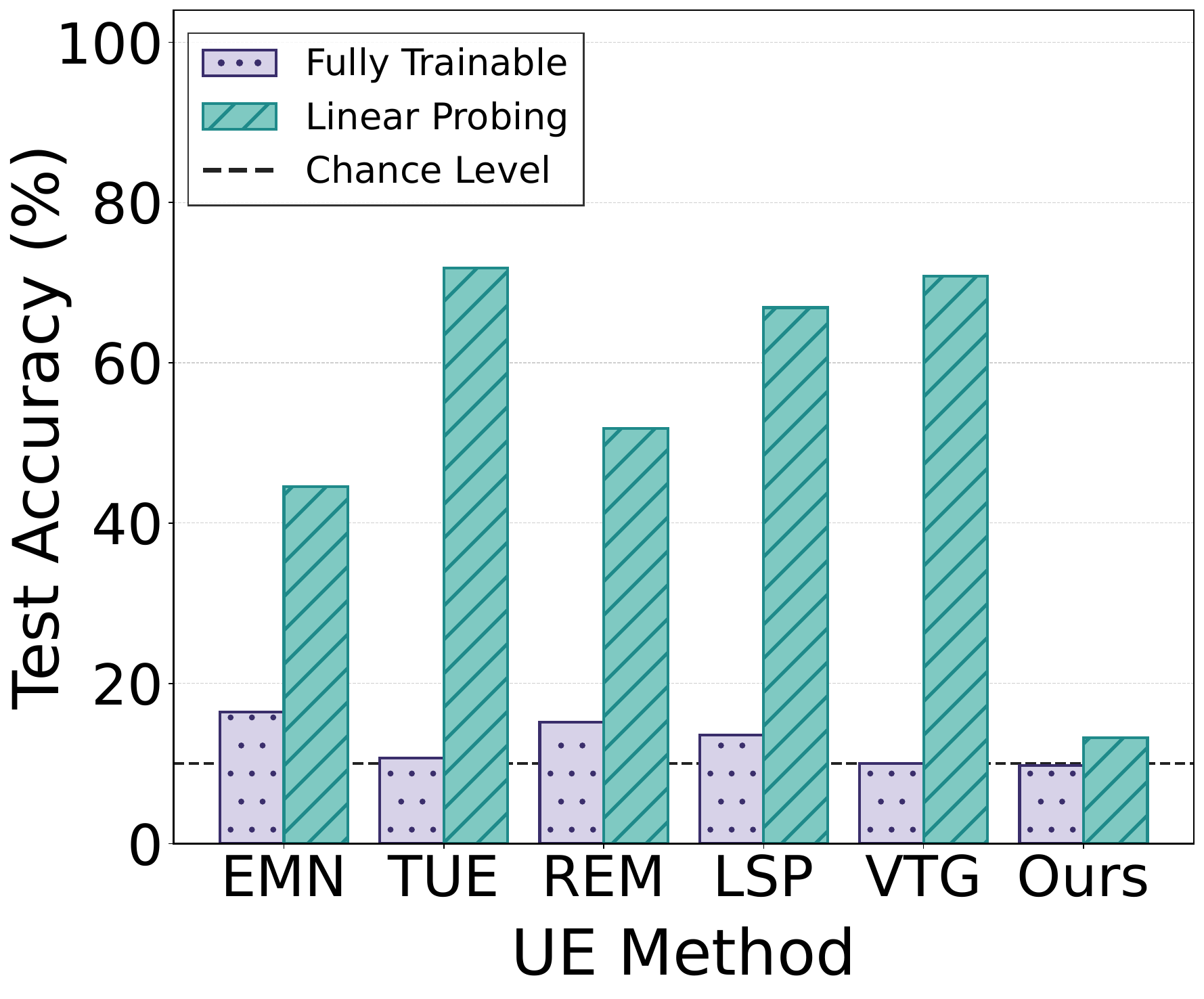}
        \caption{Fragile Unlearnability}
        \label{Fragile Unlearnability}
    \end{subfigure}
    \hspace{0.01\linewidth}
    \begin{subfigure}[b]{0.35\linewidth}
        \centering
        \includegraphics[width=\linewidth]{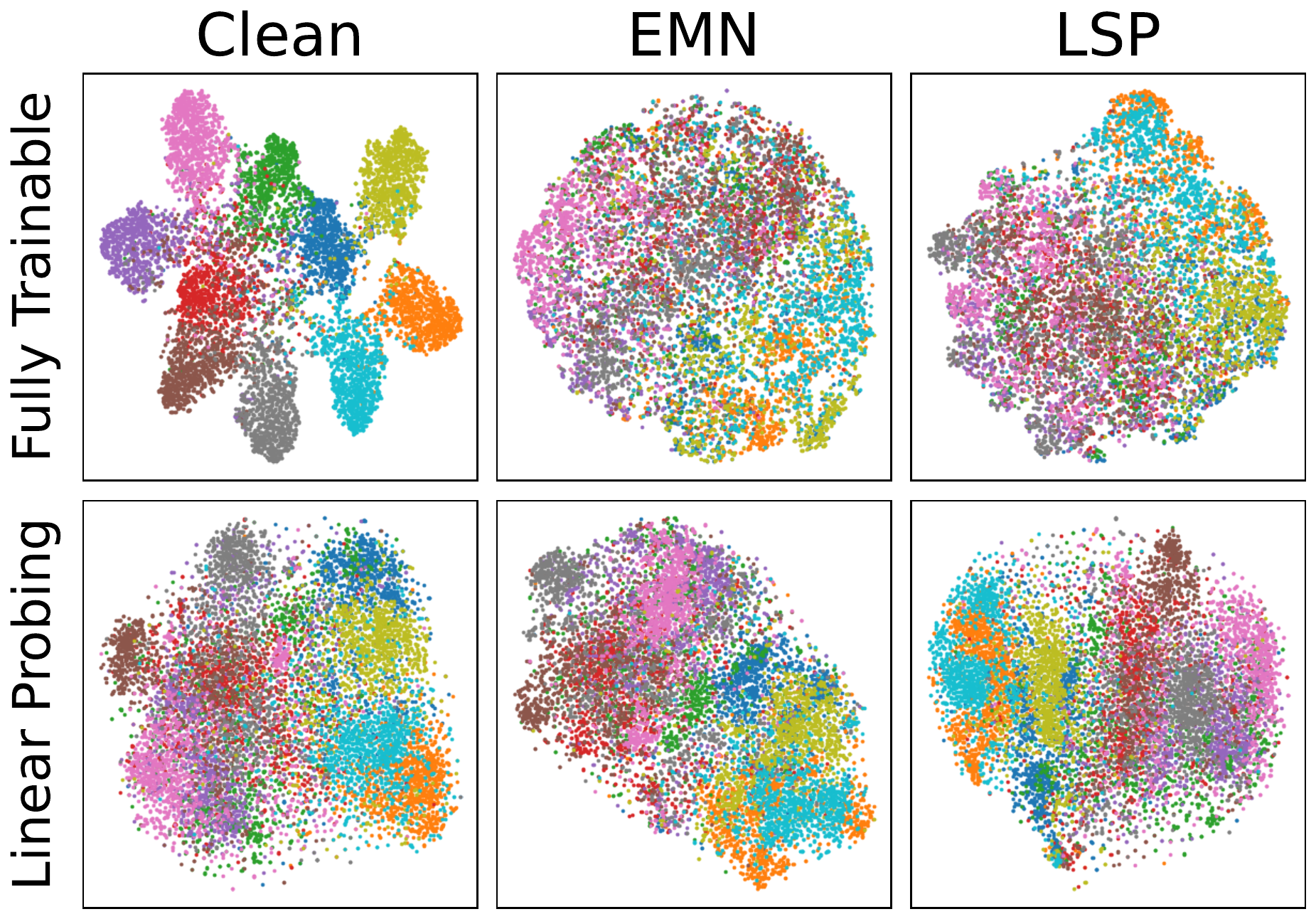}
        \caption{Linear Probing Challenge}
        \label{Linear Probing Challenge}
    \end{subfigure}
    \hspace{0.01\linewidth}
    \begin{subfigure}[b]{0.29\linewidth}
        \centering
        \includegraphics[width=\linewidth]{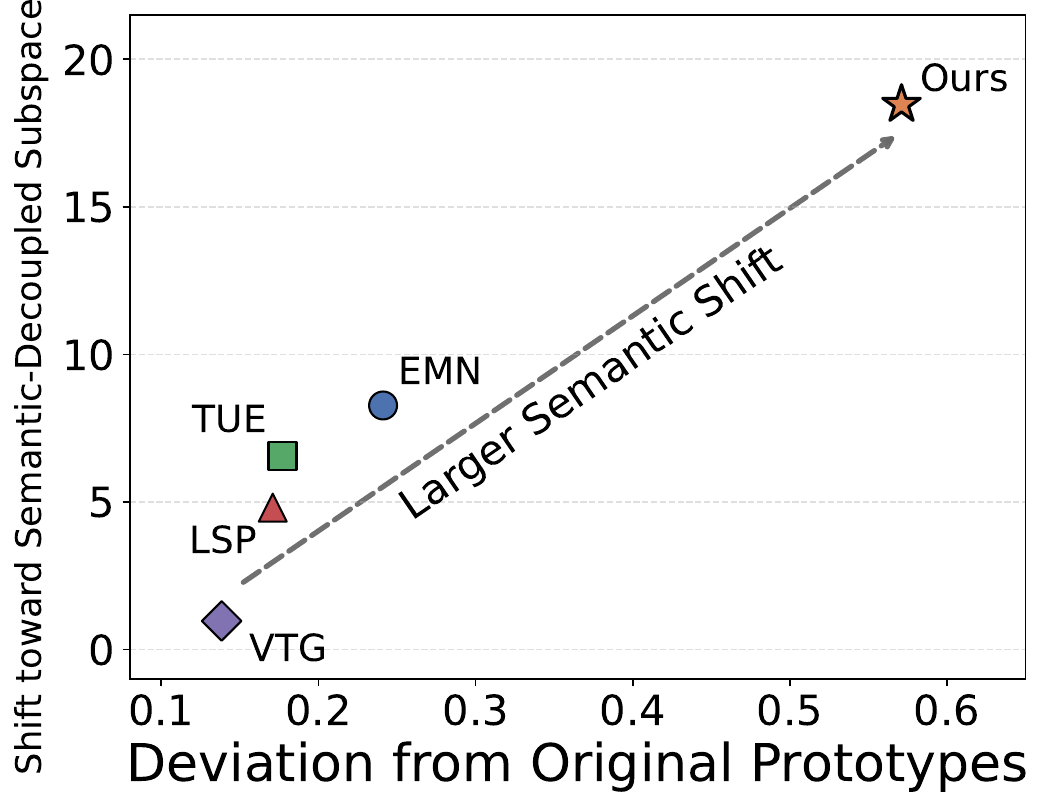}
        \caption{Semantic Shift}
        \label{Semantic Shift}
    \end{subfigure}
    \caption{Empirical analyses on how UEs behave under linear probing (ResNet-18 on CIFAR-10). (a) Existing UEs perform well in fully trainable settings but fail under linear probing. (b) t-SNE of clean test features (full illustration in Appendix~\ref{more tsne visualizations on difference between fully trainable and linear probing}). Unlike full training (top) where UEs disrupt representations, the frozen backbone in linear probing (bottom) nullifies this mechanism and preserves discriminative features. (c) Quantification of perturbation-induced semantic shift along two dimensions (details in Appendix~\ref{Quantification Details on Decision Boundary Diversion}): deviation from original prototypes and shift toward the semantic-decoupled subspace, where our method attains the largest values on both.}
    \label{teaser}
    \vspace{-15pt}
\end{figure*}

In this paper, we conduct the first UE study under linear probing and reveal a fundamental vulnerability. As illustrated in Figure~\ref{Fragile Unlearnability}, existing UEs suffer severe unlearnability degradation when an unauthorized user trains a linear head on a frozen pretrained backbone. We further investigate this phenomenon by visualizing feature representations in Fig.~\ref{Linear Probing Challenge} and discover that conventional UEs typically achieve unlearnability by injecting perturbations that corrupt the representation learning process. Nevertheless, linear probing freezes the pretrained backbone and thus is immune to such disruption, naturally invalidating this core mechanism while continuing to produce discriminative features. 

To render UEs effective against linear probing, we argue that the design principle must shift from feature disruption to decision boundary diversion. Under this paradigm, even if the backbone generates reliable class clusters, perturbations trick the linear head into fitting displaced decision boundaries. Consequently, the linear head fails to generalize to clean test data, thereby preserving unlearnability. Empirically, linear probing still yields high clean test accuracy after being trained on existing UEs (Figure~\ref{Fragile Unlearnability}), which implies that prior methods fail to induce sufficient boundary discrepancy. To quantitatively verify this deficiency, we leverage the perturbation-induced semantic shift as an implicit proxy for boundary diversion, given that decision boundaries are inherently governed by the geometry of class prototypes. As shown in Figure~\ref{Semantic Shift}, existing UEs induce only minimal deviation from original prototypes and struggle to project perturbed samples into a semantically decoupled subspace, which motivates us to design UEs explicitly tailored for decision boundary diversion.

To this end, we propose DIVERT, a novel method that enforces unlearnability against linear probing. The core idea is to explicitly divert decision boundaries away from genuine semantics. We achieve this through a two-step optimization framework that first shifts perturbed samples into a semantic-decoupled subspace and then diverts the decision boundary accordingly. In the first step, we construct synthetic class anchors within the semantic-decoupled subspace. We then optimize perturbations to push samples toward these targets, inducing spurious separability and laying the foundation for subsequent boundary diversion. In the second step, to further refine perturbations in actively tricking models into learning the spurious separability, we incorporate a surrogate linear head to simulate the linear probing procedure. Through this two-step process, DIVERT effectively establishes decision boundary discrepancies between perturbed training data and clean test data, thereby reducing test accuracy and injecting strong unlearnability. Our main contributions are summarized as follows:
\begin{itemize}
    \item We reveal a fundamental vulnerability of existing UEs under linear probing, where the frozen backbone inherently resists perturbation manipulation and invalidates their core mechanism.
    \item We propose DIVERT, a novel two-step framework that progressively diverts decision boundaries away from genuine semantics. The first step induces spurious separability within a semantic-decoupled subspace, while the second step anticipates the linear probing procedure to actively steer the decision boundary onto this synthetic discriminability.
    \item Extensive experiments demonstrate that DIVERT achieves superior unlearnability, with strong transferability across pretraining regimes, datasets, and architectures, and further generalizes to the conventional fully trainable setting.
\end{itemize}

\section{Related Work}
As machine learning systems are increasingly deployed in real-world applications, their societal implications have attracted growing research attention, spanning critical dimensions such as privacy~\citep{pu2025fedelr,weng2026gdfa}, safety~\citep{xiang2024badchain}, and fairness~\citep{shui2022learning}, and imbalanced learning~\citep{pu2025leveraging}. Among privacy-preserving machine learning studies~\citep{shokri2015privacy,guo2023domain,sun2024diffam,hong2024improving,huang2026delving}, Unlearnable Examples~\citep{li2025k,BAIT,zhu2026why,FUSE,wang2026dualbranch,zhao2026see,zhao2026textcloak} have emerged as a promising strategy for safeguarding data against unauthorized exploitation, which adds perturbations to training data such that models trained on such protected data fail to generalize to clean test data. To achieve this, mainstream approaches inject ``shortcuts'', tricking models to rely on spurious perturbation-label associations rather than acquiring genuine semantics~\citep{TUE, AR, OPS, pue}. Among UE studies, a pioneering method is Error-Minimization Noises~\citep{EMN}, which formulates a min-min optimization that alternately updates perturbations and models. Building on this foundation, subsequent works have expanded UEs along multiple directions. Several methods~\citep{TUE, UCL, wang2024efficient} extend UEs to unsupervised learning. UC~\citep{UC} and One-for-All~\citep{14A} address label-agnostic scenarios, where various labels may be assigned to the same image under different categorization criteria. A growing line of research broadens the scope beyond image classification to other tasks such as segmentation~\citep{unseg}, 3D point clouds~\citep{zhu2024toward,wang2024unlearnable} and object detection~\citep{yi2025towards}. Recent efforts further extend UEs to other modalities, including text~\citep{li2025syntax}, voice data~\citep{ge2025unlearnable} and EEG signals~\citep{meng2023user}.

Despite these progresses, existing methods predominantly assume a fully trainable threat model, overlooking the increasingly prevalent linear probing paradigm. In this paper, to the best of our knowledge, we present the first study to uncover the vulnerability of UEs under this regime. We then propose a novel framework that induces spurious linear separability and diverts the decision boundary away from true semantics, successfully rendering data unlearnable under linear probing.

\section{Methodology}
In this section, we first formalize a novel UE evaluation setting that employs linear probing with a pretrained backbone. We then propose DIVERT, a two-step optimization framework that diverts the decision boundary toward the semantic-decoupled subspace to achieve unlearnability.

\subsection{Problem Statement}
Unlike existing UE studies that assume a fully trainable target model, we introduce a more realistic setting where unauthorized users leverage a pretrained backbone and perform only linear probing. In this scenario, model backbones remain fixed during training, making the perturbations unable to disrupt internal representations and thereby invalidating the core mechanism of previous UE methods. We formalize the definition of UEs and the new evaluation scenario below.

\textbf{Threat Model.} Unlearnable examples is a data protection strategy designed to prevent unauthorized data exploitation. We assume the \textit{Defender} has full access to the data they wish to protect and may apply any perturbation scheme to make it unlearnable, subject to a bounded perturbation budget. Once the perturbed data is released, the defender cannot intervene in the training process. The \textit{Attacker} is an unauthorized party who scrapes the perturbed data to train DNNs. The attacker has full access to the perturbed dataset but possesses no knowledge of the original clean data, the perturbations, or the perturbation generation procedure. Our proposed method operates on the defender side, aiming to safeguard data against unauthorized exploitation.

\textbf{Notations and Objective.} We formulate the problem in the context of image classification via linear probing. Let \((\boldsymbol{x},y)\) be a labeled example, where \(\boldsymbol{x}\in\mathcal{X}\) is a data point, and \(y\in \mathcal{Y} = \{1, \dots, K\}\) is its corresponding label. We denote the clean training and test sets as \(\mathcal{D}_{c}\) and \(\mathcal{D}_{t}\), respectively. The goal of UEs is to transform \(\mathcal{D}_{c}\) into an unlearnable dataset \(\mathcal{D}_{u}\) by injecting perturbations \(\boldsymbol{\delta}\) into each example, yielding \(\boldsymbol{x}^\prime = \boldsymbol{x}+\boldsymbol{\delta}\). The perturbation $\boldsymbol{\delta}$ is constrained by \(\|\boldsymbol{\delta}\|_p \leq \epsilon\), where \(\lVert\cdot\lVert_p\) denotes the \(\ell_p\) norm and \(\epsilon\) is chosen to be sufficiently small to ensure imperceptibility. Consider a classification model \(f = h \circ g\), where \(g\) is a fixed pretrained feature extractor and \(h_{\theta}\) is a linear head with learnable parameters \(\theta\). Unlearnability is achieved when linear probing on \(\mathcal{D}_{u}\) with frozen \(g(\cdot)\) and trainable \(h_{\theta}(\cdot)\) fails to generalize to \(\mathcal{D}_{t}\), yielding clean test accuracy close to random guessing.

\textbf{Framework Overview.}
Since the pretrained backbone is immune to perturbation manipulation during linear probing, we shift the design principle from feature disruption to boundary diversion, aiming to enforce discrepancies between decision boundaries learned on the perturbed training set and the clean test set. To achieve this, we design DIVERT as a two-step framework. In the first step (Section~\ref{Push perturbed samples to orthogonal subspace}), we push samples into a semantically decoupled subspace to isolate them from the primary semantic features, thereby inducing spurious separability. In the second step (Section~\ref{second step}), we simulate the actual linear probing procedure to anticipate the perturbation-driven learning dynamics, which enables us to proactively divert the decision boundary onto the induced separability.

\subsection{Inducing Spurious Separability in Semantic-Decoupled Subspace}\label{Push perturbed samples to orthogonal subspace}

\textbf{Original Prototype.}
During linear probing, the pretrained feature extractor is able to encode images into cluster-wise embeddings (as illustrated in Figure~\ref{tsne visualization on perturbed training samples}), which naturally provides discriminative representations. To mislead models away from real prototypes, we construct synthetic class anchors in a semantically decoupled subspace. Specifically, we first calculate the $D$-dimensional class prototypes of the original data samples \(\mathcal{D}_{c}\) through a pretrained feature extractor $g$:
\begin{equation}
    \boldsymbol{c}_k = \frac{1}{N_k} \sum_{x \in \mathcal{D}_k} g(\boldsymbol{x}),
\end{equation}
where \(\boldsymbol{c}_k\) is the class prototype for class \(k\), $\mathcal{D}_k = \{x_i\}_{i=1}^{N_k}$ is the set of training samples belonging to class $k \in \{1,2,\dots, K\}$, and $N_k$ is the number of samples in that class.

We then define the $D$-dimensional global prototype $\boldsymbol{c}_g$ as:
\begin{equation}
    \boldsymbol{c}_g = \frac{1}{K} \sum_{k=1}^K \boldsymbol{c}_k.
\end{equation}

To capture the inter-class semantic structure while removing dataset-level bias, we construct the clean semantic basis matrix \(\mathbf{M} \in \mathbb{R}^{K \times D}\) by centering each class prototype against the global prototype:
\begin{equation}\label{eq of clean semantic basis}
    \mathbf{M}_k = \frac{\boldsymbol{c}_k - \boldsymbol{c}_g}{\lVert\boldsymbol{c}_k - \boldsymbol{c}_g\lVert_2}.
\end{equation}
where $\mathbf{M}_k$ denotes the centered clean semantic basis of class $k$, \(\lVert\cdot\lVert_2\) represents the \(\ell_2\) norm.

\textbf{Semantic-decoupled Subspace Discovery.}
To induce spurious separability, we first identify a subspace orthogonal to the primary semantic directions and construct synthetic class anchors that are semantically decoupled from the genuine class prototypes. Concretely, we apply Singular Value Decomposition (SVD) to decompose the clean class semantic basis \(\mathbf{M}\in \mathbb{R}^{K \times D}\). As shown in Eq.~\ref{SVD}, this decomposition yields a set of orthogonal basis vectors that partition the feature space into a semantic subspace and its orthogonal complement, which provides an ideal foundation for constructing artificial target anchors.
\begin{equation}\label{SVD}
\mathbf{M} = \mathbf{U} \mathbf{\Sigma} \mathbf{V}^\top,
\end{equation}
where $\mathbf{U}$ and $\mathbf{\Sigma}$ denote the left singular vectors and the diagonal matrix of singular values, respectively. \(\mathbf{V} \in \mathbb{R}^{D \times D}\) comprises the right singular vectors, forming an orthonormal basis for the feature space. Since the centered semantic basis matrix $\mathbf{M}$ has rank at most $K-1$ (see Appendix~\ref{rationale behind the Rank of Semantic-Decoupled Subspace} for further justification), the front primary vectors $\mathbf{V}_{\text{sem}}:= [v_1,\ldots,v_{K-1}] \in \mathbb{R}^{D\times (K-1)}$ capture the dominant inter-class semantic variation and constitute the semantic subspace, while the remaining complementary vectors $\mathbf{V}_{\text{comp}}:= [v_K,\ldots,v_D] \in \mathbb{R}^{D \times (D-K+1)}$ is orthogonal to principal semantics and thus constitutes the semantic-decoupled subspace. 

\textbf{Attention-driven Synthetic Anchor Construction.} To induce spurious linear separability away from true semantics, we construct synthetic class anchors within the semantic-decoupled subspace to serve as artificial targets, where we optimize perturbations to push unlearnable samples toward them. Concretely, we adopt a cross-attention mechanism~\citep{vaswani2017attention,zeng2025zeta} to form $K$ target anchors from all complementary vectors within $\mathbf{V}_{\text{comp}}$. This design fully leverages the semantic-decoupled information and fosters dynamic interaction between complementary vectors, which adaptively explores the optimal synthetic anchors. Detailed formulation is described as follows:
\begin{equation}
T_k = \frac{\sum_{j=K}^{D}\alpha_{k,j}\,v_j}{\left\lVert \sum_{j=K}^{D}\alpha_{k,j}\,v_j \right\rVert_2},
\qquad
\alpha_{k,j} = \frac{\exp\bigl(\tau\,\langle \mathrm{query}_k,\mathrm{key}_j\rangle\bigr)}{\sum_{j'=K}^{D}\exp\bigl(\tau\,\langle \mathrm{query}_k,\mathrm{key}_{j'}\rangle\bigr)},
\label{eq:attention}
\end{equation}
where for each class $k$, the target anchor $T_k$ is formed as a learnable soft combination over the semantic-decoupled basis $\mathbf{V}_{\text{comp}}$, and the full anchor set is denoted by $\mathbf{T} = [T_1, \ldots, T_K] \in \mathbb{R}^{K\times D}$. $\mathrm{query}_k$ and $\mathrm{key}_j$ represent the $\ell_2$-normalized query and key vectors obtained via learnable linear projections, and $\tau$ denotes the temperature coefficient. The basis vectors $\{v_j\}_{j=K}^{D}$ serve as fixed candidate vectors, while we update the attention module to dynamically refine the target anchors.

\textbf{Anchor Diversity Constraint.}
During optimization, the attention mechanism may produce highly similar target anchors across different classes. Such overlap directs perturbed samples toward overlapping regions in the feature space, undermining the induced spurious inter-class separability. To prevent this potential anchor collapse and maintain distinct class representations, we introduce a structural diversity loss. This objective encourages mutual orthogonality among the synthetic anchors by applying a Gram-based penalty to their pairwise inner products\footnote{For brevity, we write $\mathbf{T}$ as the optimization variable in Eq.~\ref{eq:diversity loss}. In practice, the gradient is back-propagated to the underlying attention parameters that compose $\mathbf{T}$.}:
\begin{equation}
    \min_{\mathbf{T}}\;\mathcal{L}_{\text{div}}=\sum_{i \neq j} \bigl(T_i T_j^{\top}\bigr)^2 = \bigl\lVert \mathbf{T}\mathbf{T}^{\top} - \mathbf{I}_K \bigr\rVert_{F}^{2},
    \label{eq:diversity loss}
\end{equation}
where $T_i$ is the target anchor of class $i$, $\mathbf{I}_K$ denotes the identity matrix, and \(\lVert\cdot\lVert_F\) represents the Frobenius norm. The diversity loss encourages distinct classes to be mapped to distinguishable directions in the semantic-decoupled subspace.

\textbf{Perturbation-Anchor Co-adaptation.}
To push perturbed samples to the semantic-decoupled subspace, we design a shifting loss by calculating the cosine distance between perturbed samples and synthetic anchors in the feature space, as shown in Eq.~\ref{cosine distance}. Meanwhile, to ease the shifting process given constrained perturbation budgets, we also treat the anchors as optimizable targets, where we formulate a min-min optimization framework with alternating updates, as shown in Eq.~\ref{perturbation-anchor optimization}. 
\begin{equation}\label{cosine distance}
    \mathcal{L}_{\text{shift}}(\boldsymbol{z}, y,\mathbf{T};\boldsymbol{c}_g) = d\left( \boldsymbol{z} - \boldsymbol{c}_g, T_{y} \right), 
\end{equation}
\begin{equation}\label{perturbation-anchor optimization}
        \min_{\mathbf{T}}\;\Bigl\{\,\mathbb{E}_{(\boldsymbol{x},y)\sim\mathcal{D}_c}\!\left[\min_{\|\boldsymbol{\delta}\|_{\infty} \leq \epsilon}\mathcal{L}_{\text{shift}}(\boldsymbol{z}, y, \mathbf{T}; \boldsymbol{c}_g)\right] + \lambda\mathcal{L}_{\text{div}}\,\Bigr\},
\end{equation}
where \(\boldsymbol{z}=g(\boldsymbol{x} + {\boldsymbol{\delta}})\) represents the encoded features of perturbed samples, \(d(\mathbf{u}, \mathbf{v}) = 1-\frac{\mathbf{u}^\top \mathbf{v}}{\lVert \mathbf{u} \rVert_2 \, \lVert \mathbf{v} \rVert_2}\) denotes the cosine distance. $\lambda$ is the weight hyperparameter. The cosine distance is computed in the centered feature space, where the global prototype is subtracted to mitigate potential bias. 

\subsection{Diverting Decision Boundaries via Surrogate Linear Probing}\label{second step}
Pushing perturbed samples toward synthetic anchors establishes spurious separability that deviates from the original class prototypes, laying the foundation for subsequent decision boundary diversion. To further refine perturbations, we anticipate the perturbation-driven learning dynamics and proactively simulate the real linear probing procedure. By involving a surrogate linear head in the optimization, we directly encourage perturbations to learn how to trick the model into learning the spurious separability for decision making. Concretely, we attach a surrogate linear head $h_{\theta}$ on top of the pretrained feature extractor $g$. Drawing on the error-minimization principle~\citep{EMN}, we formulate a min-min optimization that alternately updates the perturbations and the linear head to reduce the classification loss, as shown in Eq.~\ref{CE_model}. Through this process, perturbations progressively divert the decision boundaries upon the established spurious separability basis, ultimately rendering distinct decision boundaries from genuine semantics and impeding the model's generalization to clean data. 
\begin{equation}\label{CE_model}
    \underset{\theta}{\min}
    \mathbb{E}_{(\boldsymbol{x}, y) \sim \mathcal{D}_{c}}
    \left[
    \underset{\|\boldsymbol{\delta}\|_{\infty} \leq \epsilon}{\min}
    \mathcal{L}_{\mathrm{CE}}(h_{\theta}(\boldsymbol{z}), y)
    \right],
\end{equation}
where $\boldsymbol{z}=g(\boldsymbol{x} + {\boldsymbol{\delta}})$ represents the encoded features of perturbed samples, $g{(\cdot)}$, $h_{\theta}(\cdot)$ denotes the feature extractor and linear head of the surrogate, and $\mathcal{L}_{\mathrm{CE}}$ indicates the cross-entropy loss.

\subsection{Overall Optimization Procedure}
The complete optimization is formulated as a progressive two-step framework, as shown in Eq.~\ref{overall_objective}. In the first step, we attempt to shift perturbed samples into the semantic-decoupled subspace by alternately updating the perturbations $\boldsymbol{\delta}$ and the synthetic anchors $\mathbf{T}$ to minimize the shifting loss $\mathcal{L}_{\text{shift}}$. This step establishes the geometric basis to alter the decision boundary. In the second step, we incorporate a surrogate linear head $h_{\theta}$ and jointly optimize the perturbations $\boldsymbol{\delta}$ alongside both $h_{\theta}$ and $\mathbf{T}$, aiming to actively divert the learned decision boundary onto the spurious separability built in the first step. Through this two-step procedure, our method is able to generate UEs that enforce boundary discrepancies and remain effective against linear probing.
\begin{equation}\label{overall_objective}
    \left\{
    \begin{aligned}
    &\mathrm{S1}:\;\min_{\mathbf{T}}\;\Bigl\{\,\mathbb{E}_{(\boldsymbol{x},y)\sim\mathcal{D}_c}\!\left[\min_{\|\boldsymbol{\delta}\|_{\infty} \leq \epsilon}\mathcal{L}_{\text{shift}}(\boldsymbol{z}, y, \mathbf{T}; \boldsymbol{c}_g)\right] + \lambda\mathcal{L}_{\text{div}}\,\Bigr\}, \\
    &\mathrm{S2}:\;\min_{\theta, \mathbf{T}}\;\left\{\mathbb{E}_{(\boldsymbol{x}, y) \sim \mathcal{D}_c}\!\left[\min_{\|\boldsymbol{\delta}\|_{\infty} \leq \epsilon}\Big( \mathcal{L}_{\text{shift}}\big(\boldsymbol{z}, y, \mathbf{T}; \boldsymbol{c}_g\big) + \mathcal{L}_{\mathrm{CE}}\big(h_{\theta}(\boldsymbol{z}), y\big) \Big)\right] + \lambda \mathcal{L}_{\text{div}}\right\},
    \end{aligned}
    \right.
\end{equation}
where $\boldsymbol{z}\!=\!g(\boldsymbol{x} + \boldsymbol{\delta})$ denotes the perturbed features and $\lambda$ is the weight hyperparameter.

\section{Experiment}
In this section, we evaluate the proposed method under linear probing. We then examine its transferability across diverse pretraining regimes, datasets, and network architectures, and assess its resistance against defenses and applicability under the conventional fully trainable setting. Finally, we present ablation studies along with qualitative visualization analyses. 

\subsection{Experimental Setup}
\textbf{Datasets and Models.} We employ four standard benchmark datasets: CIFAR-10~\citep{krizhevsky2009learning}, CIFAR-100~\citep{krizhevsky2009learning}, SVHN~\citep{netzer2011reading}, and Tiny-ImageNet~\citep{le2015tiny}. We evaluate a variety of network architectures, including ResNet-18~\citep{resnet}, ResNet-50~\citep{resnet}, VGG-11~\citep{vgg}, DenseNet-121~\citep{DensetNet}, GoogLeNet~\citep{szegedy2015going}, and ViT~\citep{wu2022tinyvit}. Unless otherwise specified, all evaluations are conducted via linear probing with an ImageNet-pretrained backbone, where the pretrained feature extractor is frozen and only the linear head is trainable. The linear head is reinitialized to match the number of classes in each downstream dataset. We measure unlearnability by the classification accuracy on the clean test set, where lower accuracy typically indicates stronger protection.

\textbf{Baseline Methods.} We compare DIVERT with various methods, including error-minimizing noises (EMN)~\citep{EMN}, transferable unlearnable examples (TUE)~\citep{TUE}, robust error-minimizing noises (REM)~\citep{REM}, linear separable perturbations (LSP)~\citep{LSP}, convolution-based unlearnable datasets (CUDA)~\citep{CUDA}, game unlearnable example (GUE)~\citep{GUE}, and versatile unlearnable generator (VTG)~\citep{VTG}.  

\textbf{Implementation Details.} We generate perturbations under an \(\ell_\infty\) budget of $8/255$, in accordance with prior works~\citep{EMN, TUE, GUE}. During optimization, we employ an ImageNet-pretrained backbone with a reinitialized linear head as the surrogate model, trained using the SGD optimizer with a learning rate of 0.001. The training epoch is set to 60, where we craft perturbations by conducting PGD attack~\citep{pgd} with a step size of $0.8/255$ in a class-wise manner. The balancing hyperparameter $\lambda$ is set to 0.5 by default. Our method is implemented with PyTorch and runs on a single NVIDIA L40S GPU. All results are reported as averages over five runs with different random seeds.

\subsection{Main Results}
\begin{table*}[t!]
  \centering
  \caption{Test accuracy (\%) $\downarrow$ comparison across different backbones against linear probing.}
  \resizebox{\columnwidth}{!}{
\begin{tabular}{ccccccccccc}
\toprule
Dataset                    & Backbone        & Clean & EMN & TUE & REM & LSP &CUDA & GUE  & VTG & \textbf{Ours} \\ \midrule
\multirow{5}{*}{CIFAR-10}  & ResNet-18    &  80.73     & 44.54    & 71.80    & 51.81    & 66.89 & 60.43  &  80.39   &  70.82 &  \textbf{13.21}    \\
                           & ResNet-50   &  85.16     & 22.89    &  67.17   & 23.64    &  75.33 & 64.77 &      84.78 & 78.95 &  \textbf{14.29}    \\
                           & DenseNet-121 &  81.94     & 48.61    &  56.78   & 30.30    & 70.02 & 58.52  &      81.72  &77.06  &  \textbf{11.21}    \\
                          & VGG-11        &  72.01     & 62.73    & 62.15    & 41.43    & 70.55 & 63.99  &  71.82 & 64.94 & \textbf{11.63}    \\
                            & ViT & 85.01 &  70.55   & 83.70    & 40.57    &   83.35 & 65.47& 84.40  & 74.66 & \textbf{22.42}\\ \midrule
\multirow{5}{*}{CIFAR-100}  & ResNet-18    & 58.12      & 18.86    &  44.37   &  28.66   & 54.64 & 44.48  &  57.05    &  40.77  &  \textbf{3.21}    \\
                           & ResNet-50   &  63.23     & 29.48    & 29.02    & 40.01    &  50.64 & 48.35 &  62.42      & 56.65 &  \textbf{4.13}    \\
                           & DenseNet-121 & 58.66      & 26.43    &  19.28   & 20.20    & 39.14 &  39.05 & 57.58  & 39.61 &  \textbf{4.41}    \\
                          & VGG-11        &  44.82     & 31.07    & 31.91    &  22.35   &   42.13 &38.56 & 44.45  &43.73  &  \textbf{1.82}    \\
                            & ViT   & 57.86 &  39.74     & 57.50    &  33.46   & 48.05 & 39.22  & 55.56 & 56.15  &   \textbf{12.93}    \\ \midrule
\multirow{5}{*}{SVHN}  & ResNet-18    & 47.97      & 10.58    & 16.68    & 21.42    &  24.50  &20.66 &   42.47    &19.38  &  \textbf{9.16}    \\
                       & ResNet-50   & 54.04      &  11.09   &   17.71  & 48.01    &  21.22 &19.79  &   50.90    & 30.07 &  \textbf{9.56}    \\
                       & DenseNet-121 &     48.85  & 19.85    &  16.91   &  9.19   & 20.16 & 19.08  &    44.84  & 25.84  &  \textbf{6.94}    \\
                       & VGG-11        &   45.02    & 30.34    & 26.76    & 25.29    & 40.16  & 20.03 &  42.91    &  25.87 &  \textbf{9.58}    \\
                       & ViT    &  51.07     &  45.90   &  50.96   &  17.69   &  33.51 & 22.00 & 49.13       &19.02 &  \textbf{15.53}    \\ \midrule
\multirow{5}{*}{Tiny-ImageNet}      & ResNet-18    &  57.70     & 25.69    & 27.09    &  42.81   & 54.12 & 34.20  & 55.97  & 57.21 &  \textbf{7.09}    \\ 
                    & ResNet-50    &  63.66     & 16.33    &  53.39   &  65.77   & 60.87 & 39.14  &  63.49 & 35.72 &  \textbf{4.74} \\
                       & DenseNet-121 & 60.57      & 40.69    & 21.81    &  43.05   & 57.45& 37.08   & 60.24    &  55.60  &  \textbf{7.20}    \\
                       & VGG-11        &   47.96    & 42.49    & 43.09    &40.10     & 47.51 &  31.12 &  47.91   & 47.84   &  \textbf{11.73}    \\
                       & ViT    &  68.19     &  62.90   & 62.77    &  60.56   &  67.17 & 51.12 & 67.97     & 68.08  &  \textbf{10.02}    \\ \bottomrule
\end{tabular}}
        \vspace{-10pt}
  \label{main results}
\end{table*}

\textbf{Unlearnability on Various Datasets.} To demonstrate the efficacy of DIVERT, we evaluate our method against a diverse set of ImageNet-pretrained backbones. For each backbone, perturbations are optimized and evaluated under the same architecture to ensure a fair comparison. As reported in Table~\ref{main results}, our method consistently outperforms all baseline UE methods across both CNN-based and ViT-based backbones on CIFAR-10, CIFAR-100, SVHN, and Tiny-ImageNet. In most cases, our method effectively reduces test accuracy to random-guessing levels. These results highlight the superior strength of DIVERT in generating perturbations that push perturbed samples to the semantic-decoupled subspace and shift decision boundaries, successfully degrading the generalization of models to clean test data and protecting user data.

\begin{table}[t]
    \centering
    \caption{Transferability across diverse pretraining priors, where perturbations are generated with an ImageNet-pretrained surrogate ResNet-50 and applied to different pretrained backbones. Results are obtained on CIFAR-10.}
    \renewcommand{\arraystretch}{1.05}
      \setlength{\tabcolsep}{3pt}
        \vspace{4pt}
    \resizebox{\columnwidth}{!}{
    \begin{tabular}{c c c c c c c c c c}
        \toprule
        Framework  & Pretraining Data& Paradigm & Clean  & TUE & REM & LSP & GUE & VTG & \textbf{Ours} \\
        \midrule
        Standard & Places365& Supervised  & 78.08  & 64.54 & 45.26 & 62.13 & 38.37 & 20.14  &\textbf{19.43}  \\
        MoCo v3    & ImageNet& Self-Supervised &87.88  & 66.16 &15.58  & 64.13 & 36.26 &15.28  &\textbf{12.18}  \\
        CLIP       & WIT-400M& Self-Supervised & 61.72  & 22.52 & 14.49 & 36.90 & 23.28 & 43.09 & \textbf{10.02} \\
        \bottomrule
    \end{tabular}}
            \label{transferability across training regimes}
\end{table}
\textbf{Transferability Across Diverse Pretraining Regimes.}
We optimize perturbations by employing surrogates pretrained on ImageNet~\citep{deng2009imagenet} under supervised learning. However, the pretrained backbone adopted by the unauthorized user for linear probing is unknown and may differ in either the pretraining data or the training paradigm. To assess the transferability of our method under such variability, we conduct evaluations across three ResNet-50 backbones pretrained under three distinct regimes: standard supervised pretraining on Places365~\citep{zhou2017places}, self-supervised pretraining on ImageNet (MoCo v3~\citep{mocov3}), and image-text contrastive learning on WIT-400M (CLIP~\citep{CLIP}). As reported in Table~\ref{transferability across training regimes}, our method consistently reduces test accuracy across all three regimes, demonstrating that DIVERT successfully diverts the decision boundary regardless of the underlying pretraining representations.

\begin{table}[t]
    \centering
    \caption{Test accuracy (\%) $\downarrow$ of cross-dataset transferability, where perturbations are generated on Tiny-ImageNet with ResNet-18 and applied to different datasets.}
        \vspace{3pt}
    \resizebox{\columnwidth}{!}{
    \begin{tabular}{cccccccccc}
        \toprule
        Source & Target & Clean & EMN & TUE & REM & LSP & GUE & VTG & \textbf{Ours} \\
        \midrule
        \multirow{3}{*}{Tiny-ImageNet}  & CIFAR-10 &80.73  &35.39  &57.60 & 74.57 &65.68  & 77.19 & 80.67 & \textbf{11.75} \\
                                & CIFAR-100 & 58.12 &16.89  & 21.41 & 45.30 &40.02  & 55.01 & 57.55 & \textbf{4.24} \\
                                   & SVHN      & 47.97 &14.14  & 26.51 &37.02  & 23.81 &40.63  & 47.34 & \textbf{9.55} \\
        \bottomrule
    \end{tabular}}
            \label{cross-dataset transferability}
\end{table}

\textbf{Cross-Dataset Transferability.}
In practice, the data distribution encountered by unauthorized users may differ from that used for perturbation generation~\cite{zeng2023foresee, zeng2024latent, xu2026discretized}. Therefore, we further evaluate the transferability of our method across different datasets, where we optimize perturbations on Tiny-ImageNet and evaluate them on CIFAR-10, CIFAR-100, and SVHN. Since our method operates in a class-level manner, we randomly select perturbations matching the number of classes in the target dataset. For sample-wise UE methods (e.g., TUE, REM), we select perturbations according to the number of images in the target dataset. For generator-based methods (GUE and VTG), we directly apply the trained generator to produce perturbations for the target data. As presented in Table~\ref{cross-dataset transferability}, our method outperforms all baseline methods in rendering the target dataset unlearnable, demonstrating superior cross-dataset transferability.

\begin{table}[t]
  \centering
      \vspace{-7pt}
  \caption{Test accuracy (\%) $\downarrow$ of cross-architecture transferability on CIFAR-10 with ResNet-18.}
    \vspace{3pt}
  \begin{tabular}{cccccc}
    \toprule
    \multirow{2}{*}{Method} & \multicolumn{5}{c}{Network Architecture}                        \\
                                   & ResNet-50         & VGG-11        & DenseNet-121 & GoogLeNet  & ViT\\ \midrule
    Clean                             &   85.16        & 72.01         &81.94  & 81.54  &85.01      \\
    EMN                              &     27.65      & 25.34         &22.62  & 24.29  & 66.18       \\
    TUE                             &   63.59        &  68.30  & 67.53    &67.20   &81.68     \\
    REM                             &  24.32         &  37.32        &  42.99    & 46.79 & 72.78       \\
    GUE                             &  85.24        &  72.18         &  81.26  & 81.23  &84.86   \\ 
        VTG                             &  75.10        &   70.94        &  74.12  & 76.51  &84.58   \\ 
    \textbf{Ours}                    & \textbf{23.73} & \textbf{20.47} & \textbf{18.70} & \textbf{14.05} & \textbf{22.63} \\
    \bottomrule
    \end{tabular}
      \label{cross-architecture}
      \vspace{-12pt}
\end{table}
\textbf{Cross-Architecture Transferability.}
Following previous studies~\citep{EMN, TUE, GUE}, we employ a surrogate model to assist the perturbation optimization procedure. In practice, however, the network architecture that the unauthorized user adopts for training is unknown, requiring perturbations to transfer across different network architectures. To assess this transferability, we optimize perturbations using a surrogate ResNet-18 and evaluate them across diverse pretrained backbones spanning both CNN and ViT under linear probing. As shown in Table~\ref{cross-architecture}, we observe that DIVERT consistently reduces test accuracy to near chance level across all tested architectures. This consistent effectiveness across diverse backbones demonstrates that our method does not rely on architecture-specific feature representations. Rather, the induced spurious separability and decision boundary diversion generalize broadly, validating the practical applicability of DIVERT.

\begin{wraptable}{r}{0.55\textwidth}
  \centering
      \vspace{-3pt}
  \caption{Test accuracy (\%) $\downarrow$ under additional defenses against linear probing with ResNet-18, where CIFAR-10 is utilized as the target dataset.} 
    \vspace{-3pt}
      \setlength{\tabcolsep}{4pt}
\begin{tabular}{cccccc}
\toprule
Method & w/o & Cutout & CutMix & Mixup & JPEG  \\ \midrule
Clean  & 80.73    &  79.50      & 77.76       &  77.80 &  62.08   \\
EMN    & 44.54    &   43.21     &  40.30      & 46.43  &  32.32   \\
TUE    & 71.80    &   66.40     & 65.12       & 64.86 &   39.05   \\
REM    & 51.81    &  53.67      &  54.40      & 52.37 &    47.21  \\
LSP    &  66.89   &  66.17      &   67.38     & 68.56  &     32.17\\
VTG    &  70.82   &  78.55      &  75.87      &  75.76  &   49.72 \\
\textbf{Ours}   & \textbf{13.21}    &    \textbf{17.20}    &   \textbf{17.67}     &  \textbf{19.07} &  \textbf{23.15}      \\ \bottomrule
\end{tabular}
    \label{defense}
  \vspace{-1.5ex}
\end{wraptable}
\textbf{Resilience Against Defenses.} In practice, unauthorized parties may apply defensive strategies to circumvent unlearnability. We therefore evaluate the robustness of UEs to common defenses, including widely-used data augmentations (Cutout~\citep{cutout}, CutMix~\citep{cutmix}, and Mixup~\citep{mixup}) and JPEG~\citep{ISS_jpeg} compression with a quality factor of 50 (see Appendix~\ref{more jpeg defenses} for full results across quality factors). As shown in Table~\ref{defense}, even under additional defenses, our method still maintains strong unlearnability, consistently degrading test accuracy and demonstrating superior robustness compared to baselines.

\subsection{Further Analyses}
\begin{wraptable}{r}{0.5\textwidth}
  \centering
  \setlength{\tabcolsep}{2pt}
        \vspace{-10pt}
  \caption{Ablation study of DIVERT on ResNet-18.}
      \vspace{3pt}
\begin{tabular}{cccccc}
\toprule
$\mathcal{L}_{\text{shift}}$ &$\mathcal{L}_{\text{div}}$ & $\mathcal{L}_{\text{CE}}$ & CIFAR-10 & CIFAR-100 & SVHN \\ \midrule
 \checkmark  &     &    &    23.92      &   7.05        &  15.45    \\
 \checkmark  & \checkmark    &     &  18.86        &5.27          & 11.37    \\
 \checkmark  & \checkmark   & \checkmark   & \textbf{13.21}         & \textbf{3.21}          & \textbf{9.16}     \\ \bottomrule
\end{tabular}
    \label{ablation on the framework}
\end{wraptable}
\textbf{Ablation Studies.}
To examine the impact of each component within the proposed boundary diversion framework, we conduct detailed ablation studies. As reported in Table~\ref{ablation on the framework}, $\mathcal{L}_{\text{shift}}$ provides the foundation by pushing perturbed features into the semantically orthogonal subspace, yielding initial unlearnability. Building upon this, $\mathcal{L}_{\text{div}}$ prevents anchor collapse and promotes diversity among the synthetic class anchors within the semantic-decoupled subspace, further enhancing unlearnability. Finally, $\mathcal{L}_{\text{CE}}$ explicitly drives perturbations to divert the decision boundary, achieving the strongest data protection.

\textbf{Effectiveness Under the Standard Fully Trainable Setting.} The core idea of our method is to push perturbed samples toward the semantic-decoupled subspace and divert the decision boundary, which naturally extends to the conventional UE setting with a fully trainable target model. As reported in Table~\ref{fully trainable setting}, our method exhibits remarkable efficacy and achieves the lowest test accuracy among all baselines, demonstrating strong applicability under both the standard fully trainable setting and the newly proposed linear probing setting.
\begin{table}[t]
  \centering
  \caption{Test accuracy (\%) $\downarrow$ under the standard fully trainable evaluation setting on CIFAR-10.} 
    \vspace{3pt}
     \resizebox{0.8\columnwidth}{!}{
  \begin{tabular}{cccccc}
    \toprule
     Method  &  ResNet-18        & ResNet-50        & VGG-11 & DenseNet-121 & ViT \\  \midrule
    EMN                              & 16.42         &  13.45        & 16.93 & 14.71    &20.79   \\
    TUE                             &   10.67       &  12.23        & 12.79     & 17.60 & 23.25       \\
    REM                             &   15.18        & 25.57         & 47.68     &  41.54 &57.21       \\
    LSP                             &   13.54        & 15.94        &  17.15    & 17.47 &23.19        \\
    GUE                             &   13.25       &  12.97         & 23.89    & 13.71  &23.10  \\ 
    VTG                             &     9.99    &    10.78       &  10.45   &  10.16  &12.73 \\
    \textbf{Ours}                    & \textbf{9.76} & \textbf{10.02} & \textbf{9.67} & \textbf{9.98} & \textbf{11.11} \\
    \bottomrule
    \end{tabular}}
    \label{fully trainable setting}
\end{table}

\subsection{Qualitative Evaluation}
\begin{figure}[t!]
    \centering
    \includegraphics[width=\textwidth]{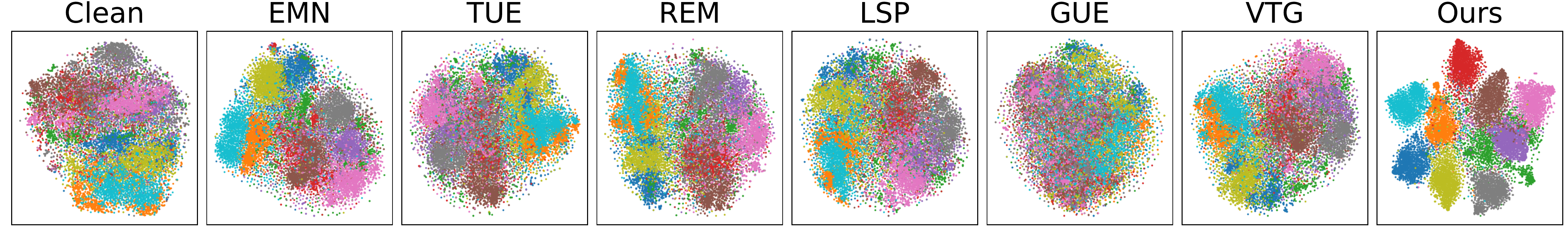}
    \caption{t-SNE visualization of the perturbed training samples on CIFAR-10.}
    \label{tsne visualization on perturbed training samples}
    \vspace{-5pt}
\end{figure}

\textbf{Visualization of Perturbed Features.}
To visually demonstrate the effect of our method, we visualize the features of perturbed training samples extracted by an ImageNet-pretrained model via t-SNE~\citep{tsne}. As illustrated in Figure~\ref{tsne visualization on perturbed training samples}, baseline UE methods yield feature distributions closely resembling those of clean data, indicating their perturbations fail to alter the underlying class structure. In contrast, our method produces markedly distinct clusters that deviate from the original distribution, confirming that pushing perturbed samples into the orthogonal semantic-decoupled subspace effectively reshapes the feature geometry and lays the foundation for diverting the decision boundary.

\begin{wrapfigure}{r}{0.45\textwidth}
    \centering
    \vspace{-3ex}
    \includegraphics[width=0.75\linewidth]{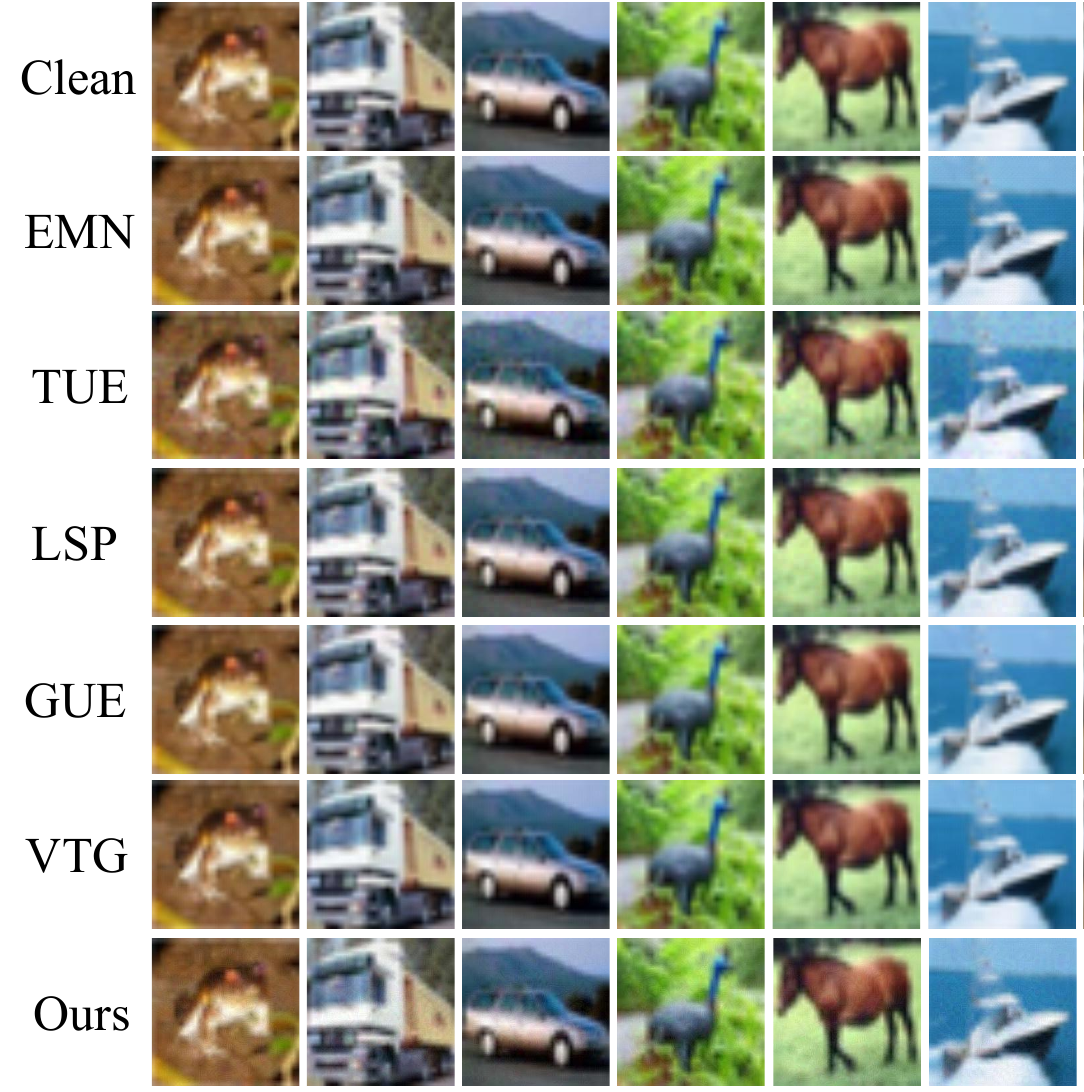}
    \caption{Unlearnable samples on CIFAR-10.}
    \label{visualization of perturbed images}
\end{wrapfigure}
\textbf{Visualization of Unlearnable Samples.}
Besides effective unlearnability, perturbations also have to be small enough to remain invisible to human eyes. In accordance with previous studies~\citep{EMN, TUE}, we have explicitly constrained the budget of perturbations to be $8/255$. To provide a more vivid qualitative assessment, we visualize our perturbed images on CIFAR-10 and make comparisons with existing UE methods. As illustrated in Figure~\ref{visualization of perturbed images}, we observe that the perturbations optimized by our method are generally imperceptible to humans. We further present more visualizations of the perturbed images on CIFAR-100, SVHN, and Tiny-ImageNet for a more comprehensive analysis, which is shown in Appendix~\ref{More Visualizations on UEs}.

\subsection{Partial Protection}
\textbf{Partial Dataset Protection.}
Standard UE evaluations typically assume that the entire training set is protected. However, real-world applications often involve partially poisoned datasets. To address this practical constraint, we follow previous studies~\citep{EMN, CUDA} to systematically evaluate the unlearnability of various methods under different protection ratios, with results summarized in Table~\ref{protection ratio}. We observe that combining perturbed data with clean samples does not yield a substantial increase in test accuracy relative to the clean-only baseline. This marginal performance difference indicates that the models are unable to extract additional semantic knowledge from the protected subset, confirming that unlearnability is effectively maintained even in mixed training environments. Furthermore, our proposed method consistently provides the most rigorous protection across all tested ratios. It strictly constrains the test accuracy below the clean baseline, demonstrating superior effectiveness.
\begin{table}[t!]
  \centering
  \caption{Test accuracy (\%) $\downarrow$ comparison with different poisoning ratios against linear probing, where we utilize ResNet-18 on CIFAR-10 during evaluation.}
  \vspace{3pt}
  \resizebox{\textwidth}{!}{
\begin{tabular}{ccccccccccc}
            \toprule
            Poison Ratio $r$ & 10\% & 20\% & 30\% & 40\% & 50\% & 60\% & 70\% & 80\% & 90\% & 100\% \\
            \midrule
            Clean ($1-r$) & 80.62 &80.46  & 79.82 & 80.32 &80.18  & 79.83 &79.53  & 78.73 & 77.66 & $-$ \\
            EMN           & 80.54 & 80.34 & 80.16 & 81.52 & 80.58 & 79.98 & 79.16 & 77.37 & 74.45 & 44.54 \\
            TUE           & 80.52 & 80.27 & 80.13 & 79.84 & 79.31 & 78.57 & 77.22 & 75.76 & 73.96 &  71.80 \\
            REM           & 80.65 & 80.36 & 80.39 & 80.20 & 80.16 & 79.89 & 79.87 & 78.44 & 75.48 & 51.81 \\
            LSP           & 80.74 &80.49  & 80.47 & 80.11 & 79.86 &79.79  &  79.32& 78.37 & 77.22  & 66.89 \\
            VTG           & 80.83 & 80.71 & 80.50 & 80.48 &80.25  & 80.21 & 80.14 & 80.53 & 79.30 & 70.82 \\
            \textbf{Ours} & \textbf{80.39} & \textbf{80.22} & \textbf{79.76} & \textbf{79.42} & \textbf{79.20} & \textbf{78.34} & \textbf{77.07} & \textbf{75.72} & \textbf{71.01} & \textbf{13.21} \\
            \bottomrule
        \end{tabular}}
    \label{protection ratio}
\end{table}
\begin{figure}[t]
    \centering
    \includegraphics[width=\textwidth]{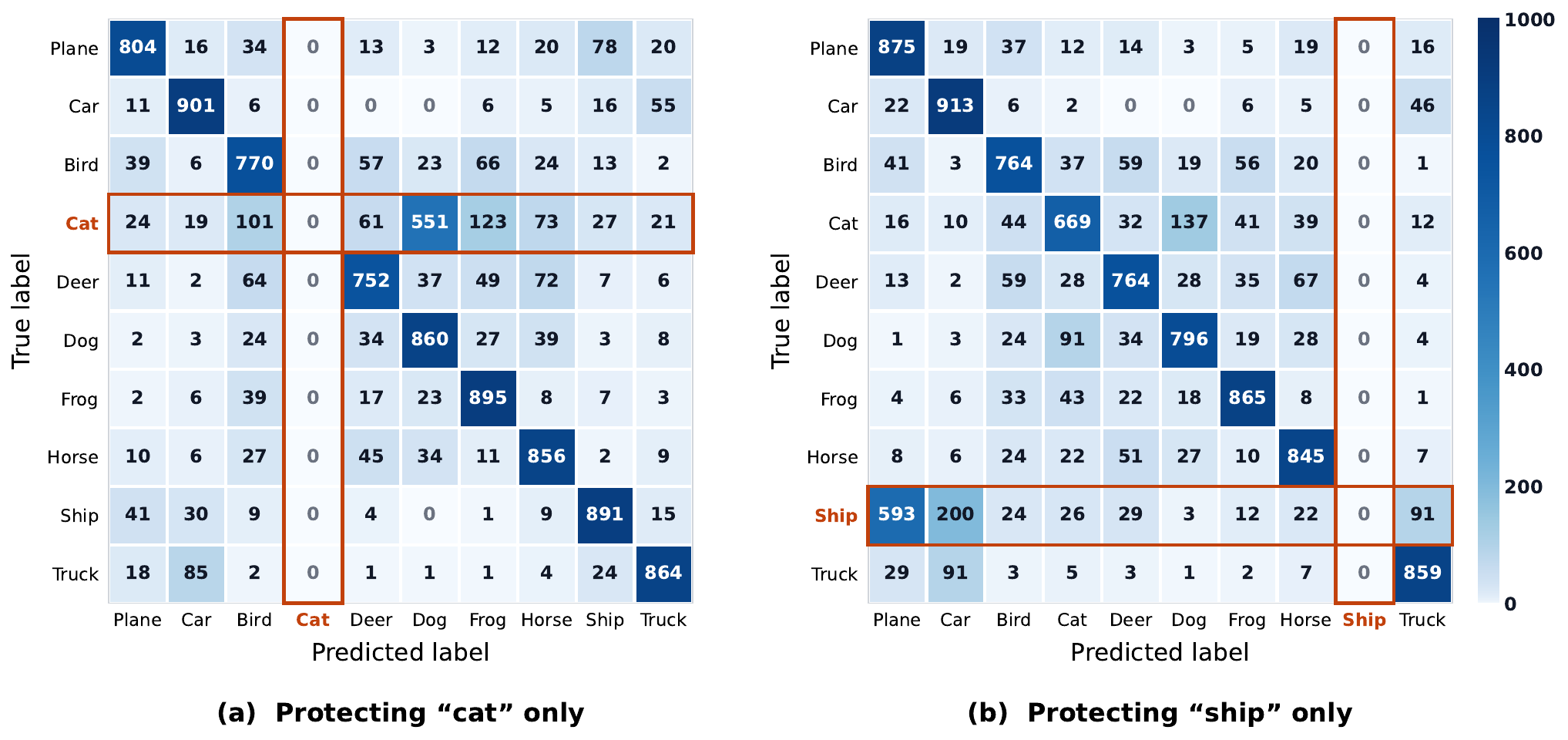}
    \caption{Confusion matrices for partial class protection on CIFAR-10, where perturbations are applied only to training samples from the ``Cat'' or ``Ship'' class.}
    \label{Protect specific class}
    \vspace{-5pt}
\end{figure}

\textbf{Partial Class Protection.}
We further evaluate DIVERT on CIFAR-10 by perturbing all training samples from either the ``Cat'' or ``Ship'' class while leaving the remaining classes clean. As shown in Figure~\ref{Protect specific class}, clean-test accuracy on the protected class drops to 0\% in both settings, with all test samples from that class misclassified. These results demonstrate that DIVERT can provide effective class-specific protection even when full-dataset protection is difficult to achieve.

\section{Conclusion}
In this paper, we present the first study of UEs under linear probing and uncover a fundamental vulnerability. We empirically show that previous UEs operate by disrupting clean feature representations, a mechanism that struggles when the backbone is frozen and leaves representations immune to such disruption. To address this limitation, we introduce DIVERT, a two-step optimization framework. DIVERT first constructs synthetic class anchors within the semantic-decoupled subspace and pushes samples toward them to induce spurious separability. It then refines the perturbations under a simulated linear probing procedure to actively drive decision boundary diversion. Extensive experiments demonstrate that DIVERT achieves strong unlearnability across diverse datasets and backbones.  

\textbf{Limitations.} Our work explores unlearnability within the image modality. Since linear probing can also be applied in other modalities and potentially affect unlearnability, extending DIVERT accordingly is left for future work. Moreover, partial protection remains a common challenge for UE methods, as the remaining clean samples can sustain high overall accuracy. Nevertheless, DIVERT-protected samples provide only little additional learnable semantic information.

\begin{ack}
This work is supported by the Natural Sciences and Engineering Research Council of Canada (NSERC), Discovery Grants program.
\end{ack}



{
\small
\bibliographystyle{unsrt}
\bibliography{neurips_2026}
}

\newpage
\appendix
\section*{Appendix: Table of Contents}
\vspace{2ex}
\begin{itemize}[label={},leftmargin=1.5em,labelsep=0pt,align=left, topsep=0ex, partopsep=0pt, itemsep=2ex]
    \item \textbf{\ref{More Details of the Proposed Method}\quad \nameref{More Details of the Proposed Method} \dotfill \pageref{More Details of the Proposed Method}}
        \begin{itemize}[label={}, labelsep=5pt, leftmargin=2em, itemsep=2ex, topsep=2ex]
            \item \ref{more tsne visualizations on difference between fully trainable and linear probing}\quad \nameref{more tsne visualizations on difference between fully trainable and linear probing} \dotfill \pageref{more tsne visualizations on difference between fully trainable and linear probing}
            \item \ref{Quantification Details on Decision Boundary Diversion}\quad \nameref{Quantification Details on Decision Boundary Diversion} \dotfill \pageref{Quantification Details on Decision Boundary Diversion}
            \item \ref{rationale behind the Rank of Semantic-Decoupled Subspace}\quad \nameref{rationale behind the Rank of Semantic-Decoupled Subspace} \dotfill \pageref{rationale behind the Rank of Semantic-Decoupled Subspace}
            \item \ref{Choice of SVD for Semantic Decomposition}\quad \nameref{Choice of SVD for Semantic Decomposition} \dotfill \pageref{Choice of SVD for Semantic Decomposition}
            \item \ref{Evidence of Boundary Diversion}\quad \nameref{Evidence of Boundary Diversion} \dotfill \pageref{Evidence of Boundary Diversion}
            \item \ref{Technical Advance over LSP}\quad \nameref{Technical Advance over LSP} \dotfill \pageref{Technical Advance over LSP}
        \end{itemize}
    \item \textbf{\ref{More Experimental Details} \quad\nameref{More Experimental Details} \dotfill \pageref{More Experimental Details}}
    \begin{itemize}[label={}, labelsep=5pt, leftmargin=2em, itemsep=2ex, topsep=2ex]
            \item \ref{Datasets}\quad \nameref{Datasets} \dotfill \pageref{Datasets}
            \item \ref{Implementation Details}\quad \nameref{Implementation Details} \dotfill \pageref{Implementation Details}
        \end{itemize}
    \item \textbf{\ref{more experiments}\quad \nameref{more experiments} \dotfill \pageref{more experiments}}
        \begin{itemize}[label={}, labelsep=5pt, leftmargin=2em, itemsep=2ex, topsep=2ex]
            \item \ref{Evaluation on Fine-grained Datasets}\quad \nameref{Evaluation on Fine-grained Datasets} \dotfill \pageref{Evaluation on Fine-grained Datasets}
            \item \ref{Protection without Ground-Truth Labels}\quad \nameref{Protection without Ground-Truth Labels} \dotfill \pageref{Protection without Ground-Truth Labels}
            \item \ref{Surrogate Model Sensitivity}\quad \nameref{Surrogate Model Sensitivity} \dotfill \pageref{Surrogate Model Sensitivity}
            \item \ref{Hyperparameter Sensitivity of Weight Coefficient}\quad \nameref{Hyperparameter Sensitivity of Weight Coefficient} \dotfill \pageref{Hyperparameter Sensitivity of Weight Coefficient}
            \item \ref{Impact of Perturbation Budget}\quad \nameref{Impact of Perturbation Budget} \dotfill \pageref{Impact of Perturbation Budget}
            \item \ref{more jpeg defenses}\quad \nameref{more jpeg defenses} \dotfill \pageref{more jpeg defenses}
        \end{itemize}
    \item \textbf{\ref{More Analyses} \quad\nameref{More Analyses} \dotfill \pageref{More Analyses}}
    \begin{itemize}[label={}, labelsep=5pt, leftmargin=2em, itemsep=2ex, topsep=2ex]
            \item \ref{Performance Gap between CNN and ViT}\quad \nameref{Performance Gap between CNN and ViT} \dotfill \pageref{Performance Gap between CNN and ViT}
            \item \ref{Mechanism of Cross-Architecture Transferability}\quad \nameref{Mechanism of Cross-Architecture Transferability} \dotfill \pageref{Mechanism of Cross-Architecture Transferability}
        \end{itemize}
    \item \textbf{\ref{Computational Cost} \quad\nameref{Computational Cost} \dotfill \pageref{Computational Cost}}
    \item \textbf{\ref{More Visualizations on UEs}\quad \nameref{More Visualizations on UEs} \dotfill \pageref{More Visualizations on UEs}}
    \item \textbf{\ref{Discussion on Potential Implications}\quad \nameref{Discussion on Potential Implications} \dotfill \pageref{Discussion on Potential Implications}}
    \item \textbf{\ref{Broader Impacts}\quad \nameref{Broader Impacts} \dotfill \pageref{Broader Impacts}}
\end{itemize}

\newpage

\section{More Details of the Proposed Method}\label{More Details of the Proposed Method}
\subsection{More Qualitative Evidence of the Inherent Challenge against Linear Probing}\label{more tsne visualizations on difference between fully trainable and linear probing}
\begin{figure}[h]
    \centering
    \includegraphics[width=\textwidth]{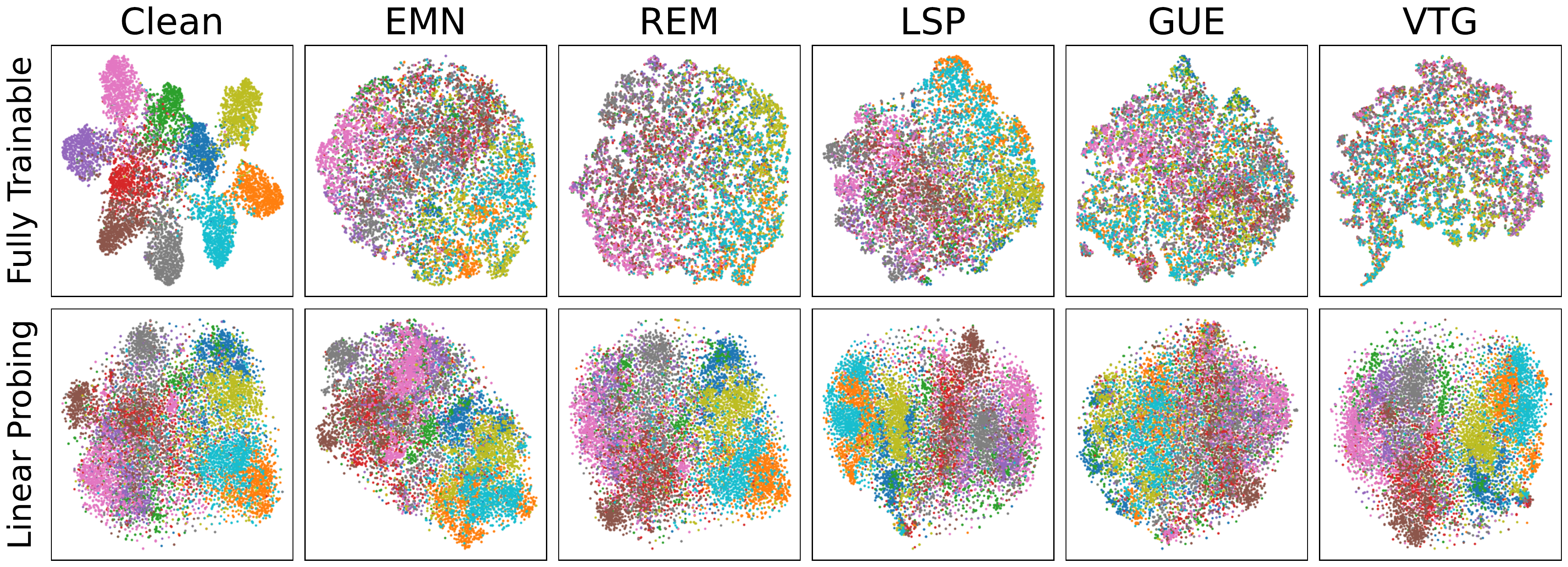}
    \caption{t-SNE visualization of clean test features under fully trainable and linear probing settings.}
    \label{more tsne visualizations}
\end{figure}
We provide additional t-SNE visualizations of clean test features in Figure~\ref{more tsne visualizations}, where the models are trained on perturbed data under either the fully trainable or the linear probing setting. As shown in the first row, existing UE methods generally achieve unlearnability by disrupting the model's feature representations on clean data, where features of different classes become heavily entangled and exhibit no clear class-wise separability. In contrast, under the linear probing setting (second row), the pretrained backbone remains frozen throughout training and only the linear head is updated. Consequently, the backbone is immune to perturbation-induced disruption and continues to produce discriminative features on clean test data. This fundamental discrepancy underscores the inherent challenge of injecting unlearnability under linear probing. 

\subsection{Details for Quantifying Semantic Shift}\label{Quantification Details on Decision Boundary Diversion}
To quantify how each UE method alters samples in the feature space, we report two complementary metrics in Figure~\ref{Semantic Shift}: \textit{Deviation from Original Prototypes} and \textit{Shift toward the Semantic-Decoupled Subspace}. Both metrics are computed on the CIFAR-10 training set using an ImageNet-pretrained ResNet-18 backbone. The detailed computation procedure is described below.

For each clean image $\boldsymbol{x}$ and its perturbed version $\boldsymbol{x}^\prime = \boldsymbol{x} + \boldsymbol{\delta}$, we extract the corresponding features $\boldsymbol{z} = g(\boldsymbol{x})$ and $\boldsymbol{z}^\prime = g(\boldsymbol{x}^\prime)$ with the frozen pretrained backbone. The two metrics also build upon several variables defined in Sec.~\ref{Push perturbed samples to orthogonal subspace}, including the per-class prototype $\boldsymbol{c}_k$ (the mean clean features of class $k$), the global prototype $\boldsymbol{c}_g$ (the mean of all class prototypes), and the semantic basis $\mathbf{V}_{\text{sem}}\in \mathbb{R}^{D\times (K-1)}$ together with its orthogonal complement $\mathbf{V}_{\text{comp}}\in \mathbb{R}^{D\times (D-K+1)}$, both obtained by SVD on the centered semantic matrix $\mathbf{M}\in \mathbb{R}^{K\times D}$. Intuitively, $\mathbf{V}_{\text{sem}}$ spans the directions along with clean class clusters, while $\mathbf{V}_{\text{comp}}$ spans the semantic-decoupled subspace orthogonal to it.

\textbf{Deviation from Original Prototypes.} This metric measures how far the perturbed feature drifts from its corresponding clean class prototype. To eliminate dataset-level bias, we center both the perturbed feature $\boldsymbol{z}^\prime$ and the target prototype $\boldsymbol{c}_k$ (class $k$) by subtracting the global prototype $\boldsymbol{c}_g$. The deviation is then computed as the cosine distance between the two centered vectors:
\begin{equation}
\mathcal{D}_{\mathrm{deviation}}= 1 - \frac{(\boldsymbol{z}^\prime - \boldsymbol{c}_g)^\top (\boldsymbol{c}_k - \boldsymbol{c}_g)}{\|\boldsymbol{z}^\prime - \boldsymbol{c}_g\|_2 \, \|\boldsymbol{c}_k - \boldsymbol{c}_g\|_2},
\end{equation}

where larger values indicate greater dissimilarity between the perturbed sample and its ground-truth class prototype, reflecting a stronger deviation from the original semantic cluster. We reported the averaged values over all training samples in Figure~\ref{Semantic Shift}, where our method achieves the highest deviation among all baselines.

\textbf{Shift toward the Semantic-Decoupled Subspace.} This metric quantifies how strongly the perturbations push samples into the semantic-decoupled subspace. Let $\Delta \boldsymbol{z} = \boldsymbol{z}^\prime - \boldsymbol{z}$ denote the feature displacement induced by the perturbation. We measure this shift by projecting $\Delta \boldsymbol{z}$ onto $\mathbf{V}_{\text{comp}}$:
\begin{equation}
\mathcal{P}_{\text{shift}} = \left\lVert \mathbf{V}_{\text{comp}}^{\top}\, \Delta \mathbf{z} \right\rVert_2,
\label{eq:metric-comp-shift}
\end{equation}

where \(\lVert\cdot\lVert_2\) denotes the \(\ell_2\) norm. A larger $\mathcal{P}_{\text{shift}}$ indicates that the perturbation moves the sample further into the semantic-decoupled subspace. The reported values in Figure~\ref{Semantic Shift} are averaged over all training samples, where DIVERT attains the largest shift among all methods.

Overall, $\mathcal{D}_{\mathrm{deviation}}$ captures how far a perturbed sample departs from its original semantics, while $\mathcal{P}_{\text{shift}}$ characterizes how much of this displacement falls into the semantic-decoupled subspace. Together, they show that DIVERT successfully pushes perturbed samples away from clean prototypes and toward the orthogonal subspace, empirically supporting the boundary-diversion mechanism.

\subsection{Justification for the Rank of the Semantic Basis Matrix}\label{rationale behind the Rank of Semantic-Decoupled Subspace}
In Section~\ref{Push perturbed samples to orthogonal subspace}, we state that the centered semantic basis matrix $\mathbf{M} \in \mathbb{R}^{K \times D}$ has a rank of at most $K - 1$. This arises directly from the mean-centering operation during its construction.

Specifically, before applying $\ell_2$ normalization, let the centered prototype for class $k$ be denoted as $\boldsymbol{\tilde{c}}_k = \boldsymbol{c}_k - \boldsymbol{c}_g$. By definition, the global prototype $\boldsymbol{c}_g$ is the mean of all class prototypes. Consequently, the sum of all centered prototypes strictly equals the zero vector:
\begin{equation}
    \sum_{k=1}^K \boldsymbol{\tilde{c}}_k = \sum_{k=1}^K \boldsymbol{c}_k - K \cdot \boldsymbol{c}_g = \mathbf{0}.
\end{equation}
This linear dependence implies that one vector can always be expressed as a linear combination of the others. Therefore, the $K$ centered prototypes can span a subspace of dimension at most $K - 1$. 

In Eq.~\ref{eq of clean semantic basis}, the $k$-th row of $\mathbf{M}$ (denoted as $\mathbf{M}_k$) is obtained by scaling $\tilde{c}_k$ by a non-zero scalar factor ($1 / \|\tilde{c}_k\|_2$). Since scalar multiplication does not alter the geometric span of the vectors, the row space of $\mathbf{M}$ remains identical to the subspace spanned by $\{\tilde{c}_k\}_{k=1}^K$. Thus, the rank of $\mathbf{M}$ is inherently bounded by $K - 1$.

\subsection{Choice of SVD for Semantic Decomposition}\label{Choice of SVD for Semantic Decomposition}
\begin{table}[ht]
    \centering
    \setlength{\tabcolsep}{8pt}
    \vspace{-1em}
    \caption{Test accuracy (\%) $\downarrow$ comparison between different decomposition strategies on CIFAR-10 with pretrained ResNet-18 under linear probing.}
    \label{tab:svd_qr}
    \vspace{1em}
    \begin{tabular}{cc}
        \toprule
        Decomposition & Test accuracy (\%) $\downarrow$ \\
        \midrule
        QR & 14.38 \\
        SVD (\textbf{Ours})
        & \textbf{13.21} \\
        \bottomrule
    \end{tabular}
\end{table}
We adopt SVD to obtain orthonormal bases for the class-prototype matrix and its orthogonal complement. The singular values characterize the strength of inter-class variation along the corresponding directions and help determine the numerical rank of the matrix, thereby identifying the informative components in high-dimensional features. This provides a convenient construction for separating the directions captured by the clean class prototypes from the complementary subspace used to form synthetic anchors. To examine the dependence on this decomposition, we replace SVD with a QR-based orthogonal-complement construction using the same class prototypes. As shown in Table~\ref{tab:svd_qr}, the QR-based variant achieves similar performance compared with the SVD-based construction. Both variants achieve low clean test accuracy, suggesting that effective protection is not specific to SVD and can also be achieved through an alternative construction of the semantic-decoupled subspace.

\subsection{Empirical Evidence of Boundary Diversion}\label{Evidence of Boundary Diversion}
\begin{table}[h]
    \centering
    \setlength{\tabcolsep}{8pt}
    \vspace{-1em}
    \caption{Accuracy (\%) on perturbed CIFAR-10 training samples
    and their paired clean counterparts with pretrained ResNet-18 under
    linear probing.}
    \label{tab:boundary_diversion}
        \vspace{1em}
    \begin{tabular}{ccc}
        \toprule
        Method & Perturbed Samples $\uparrow$
        & Clean Counterparts $\downarrow$ \\
        \midrule
        EMN & 96.05 & 44.83 \\
        LSP & 80.50 & 67.94 \\
        \textbf{Ours} & \textbf{99.99} & \textbf{10.63} \\
        \bottomrule
    \end{tabular}
\end{table}
To examine whether the learned classifier relies on perturbation-induced separability that shifts the decision boundary, we train a linear head on the perturbed CIFAR-10 training set using a frozen ImageNet-pretrained ResNet-18. We then evaluate the same classifier on the perturbed training samples and their paired clean counterparts. As shown in Table~\ref{tab:boundary_diversion}, DIVERT achieves 99.99\% accuracy on the perturbed samples but only 10.63\% on their clean counterparts, yielding a larger accuracy gap than EMN and LSP. This discrepancy supports the classifier's reliance on perturbation-dependent separability and provides empirical evidence on the boundary-diversion mechanism.

\subsection{Comparison with LSP}\label{Technical Advance over LSP}
LSP~\citep{LSP} also builds on linearly separable perturbations. However, we note that DIVERT is inherently different from LSP in how it establishes linear separability and its relation to the clean semantic geometry. We discuss these differences below from three aspects.

\textbf{Optimization Space.} LSP constructs linearly separable perturbations in pixel space and relies on models trained from random initialization to learn the resulting shortcuts. However, pixel-space separability is not necessarily preserved by a pretrained backbone. DIVERT directly induces separability in the pretrained feature space by pushing perturbed features toward synthetic class anchors, making its optimization better aligned with the linear probing setting.

\textbf{Semantic Dependence.} LSP generates perturbations without access to the original data and does not explicitly account for the clean semantic geometry. Consequently, its construction does not ensure that the learned decision boundary deviates from this geometry. DIVERT uses clean class prototypes to decompose the feature space via SVD and employs cross-attention to construct synthetic anchors within the semantic-decoupled subspace. This design encourages the linear head to rely on spurious separability rather than the original prototype structure.

\textbf{Empirical Comparison.} The results in Table~\ref{main results} show that DIVERT achieves stronger unlearnability than LSP under linear probing. The t-SNE visualizations in Figure~\ref{tsne visualization on perturbed training samples} further provide a qualitative comparison of how the two methods affect feature distributions.

\section{More Experimental Details}\label{More Experimental Details} 
\subsection{Datasets}\label{Datasets}
\textbf{CIFAR-10/100.} Both CIFAR-10 and CIFAR-100~\citep{krizhevsky2009learning} consist of 60,000 natural images at a resolution of 32 × 32 with 3 color channels, split into 50,000 samples for training and 10,000 for testing. They differ in label granularity, covering 10 and 100 object categories, respectively.

\textbf{SVHN.} The Street View House Numbers (SVHN) dataset~\citep{netzer2011reading} is collected from house number plates in Google Street View imagery. It comprises 73,257 images for training and 26,032 for evaluation, spanning 10 digit categories (0–9). Each sample is a 32 × 32 RGB crop centered on a single digit.

\textbf{Tiny-ImageNet.} Drawn from ImageNet, Tiny-ImageNet~\citep{le2015tiny} covers 200 object categories. Each class provides 500 training samples and 50 validation samples, yielding 100,000 and 10,000 images, respectively. All images are resized to 64 × 64 with 3 color channels.

\subsection{Implementation Details}\label{Implementation Details}
During linear probing, all target models are pretrained on ImageNet and equipped with a randomly initialized linear head tailored to downstream datasets. For CNN-based architectures, we adopt the ImageNet-pretrained models provided by torchvision. For vision transformers, we employ Microsoft TinyViT~\citep{wu2022tinyvit}. Since the pretrained backbone is trained on the high-resolution ImageNet dataset and remains frozen, we upsample all downstream datasets to $224\times224$ resolution during linear probing. All baseline methods are reproduced at the same resolution to ensure a fair comparison.

\section{More Experiments}\label{more experiments}
\subsection{Evaluation on Fine-Grained Datasets}\label{Evaluation on Fine-grained Datasets}
\begin{table}[h]
    \centering
    \caption{Test accuracy (\%) $\downarrow$ on the fine-grained Stanford Cars with pretrained ResNet-18 under linear probing.}
    \vspace{1em}
    \begin{tabular}{cc}
        \toprule
        Method & Test accuracy (\%) $\downarrow$ \\
        \midrule
        Clean  & 46.62 \\
        EMN    & 28.26 \\
        LSP    & 35.32 \\
        \textbf{Ours} & \textbf{9.34} \\
        \bottomrule
    \end{tabular}
        \label{stanford_cars}
\end{table}
To broaden our evaluation, we additionally assess DIVERT on Stanford Cars~\citep{krause20133d}, a fine-grained classification dataset containing 16,185 images from 196 car categories. Recognizing these categories requires distinguishing subtle visual differences, providing a challenging complement to the coarse-grained benchmarks.
We conduct the evaluation using ResNet-18 under linear probing. As shown in Table~\ref{stanford_cars}, DIVERT reduces clean-test accuracy from 46.62\% to 9.34\%. These results demonstrate that DIVERT provides the strongest protection among the evaluated baseline methods and remains effective in the fine-grained classification setting.

\subsection{Protection without Ground-Truth Labels}\label{Protection without Ground-Truth Labels}
\begin{table}[h]
    \centering
    \vspace{-1em}
    \caption{Test accuracy (\%) $\downarrow$ on CIFAR-10 and CIFAR-100. DIVERT uses CLIP-based pseudo-labels throughout its protection pipeline. }
    \label{tab:without_ground_truth_labels}
    \vspace{1em}
    \begin{tabular}{cccccc}
        \toprule
        Dataset & Clean & EMN & LSP & GUE & \textbf{Ours} \\
        \midrule
        CIFAR-10  & 80.73 & 44.54 & 66.89 & 80.39 & \textbf{15.69} \\
        CIFAR-100 & 58.12 & 18.86 & 54.64 & 57.05 & \textbf{4.95}  \\
        \bottomrule
    \end{tabular}
\end{table}
The main formulation of DIVERT uses class labels to construct prototypes, associate samples with anchors and class-wise perturbations, and optimize the surrogate classification objective. However, in many practical settings, label information is not available~\citep{fang2025benefits,fang2025homophily,xu2025unraveling}. To extend our evaluation to settings without ground-truth labels, we extract features using a frozen CLIP ViT-B/32 image encoder, owing to its strong semantic alignment capability~\cite{zhang2024user,ji2024hierarchical,ye2024progressive,ji2025visual}, and apply K-means clustering to obtain pseudo-labels. These pseudo-labels replace ground-truth labels throughout the two-stage protection pipeline. As shown in Table~\ref{tab:without_ground_truth_labels}, DIVERT achieves clean-test accuracies of 15.69\% on CIFAR-10 and 4.95\% on CIFAR-100, which yields the lowest accuracy among baseline methods. These results provide preliminary evidence that DIVERT remains effective with cluster-derived supervision, even though such pseudo-label supervision contains label noise~\citep{guo2023label,guo2024learning,guo2026addressing}, supporting its applicability when ground-truth labels are unavailable during perturbation generation.

\subsection{Surrogate Model Sensitivity}\label{Surrogate Model Sensitivity}
\begin{table}[h]
    \centering
    \setlength{\tabcolsep}{5pt}
        \vspace{-1em}
    \caption{Sensitivity to surrogate architecture, pretraining dataset,
    and pretraining paradigm. We report clean test accuracy (\%) $\downarrow$
    under linear probing.}
    \label{tab:surrogate_sensitivity}
    \vspace{1em}
    \begin{tabular}{cccc}
        \toprule
        Surrogate & Pretraining dataset & Pretraining paradigm
        & \textbf{Ours} \\
        \midrule
        \multirow{2}{*}{ResNet-18} & ImageNet-1K & Supervised & 13.21 \\
         & Places365   & Supervised & 14.50 \\ \midrule
        \multirow{3}{*}{ResNet-50} & ImageNet-1K & Supervised & 14.29 \\
         & ImageNet-1K & Self-supervised (Barlow Twins) & 15.90 \\
         & ImageNet-1K & Self-supervised (DINO) & 15.93 \\
        \bottomrule
    \end{tabular}
\end{table}
We further evaluate the sensitivity of DIVERT to the surrogate model used for perturbation generation. The evaluated configurations cover different architectures, pretraining datasets (ImageNet-1K~\citep{deng2009imagenet} and Places365~\citep{zhou2017places}), and pretraining paradigms, including supervised learning and self-supervised learning. As shown in Table~\ref{tab:surrogate_sensitivity}, our method reduces the clean-test accuracy to nearly random-guessing levels across the evaluated configurations. The consistently low accuracies indicate that DIVERT retains effective protection beyond the default ImageNet-supervised surrogate.

\subsection{Hyperparameter Sensitivity of Weight Coefficient}\label{Hyperparameter Sensitivity of Weight Coefficient}
\begin{figure}[h]
    \centering
    \vspace{-3ex}
    \includegraphics[width=0.7\columnwidth]{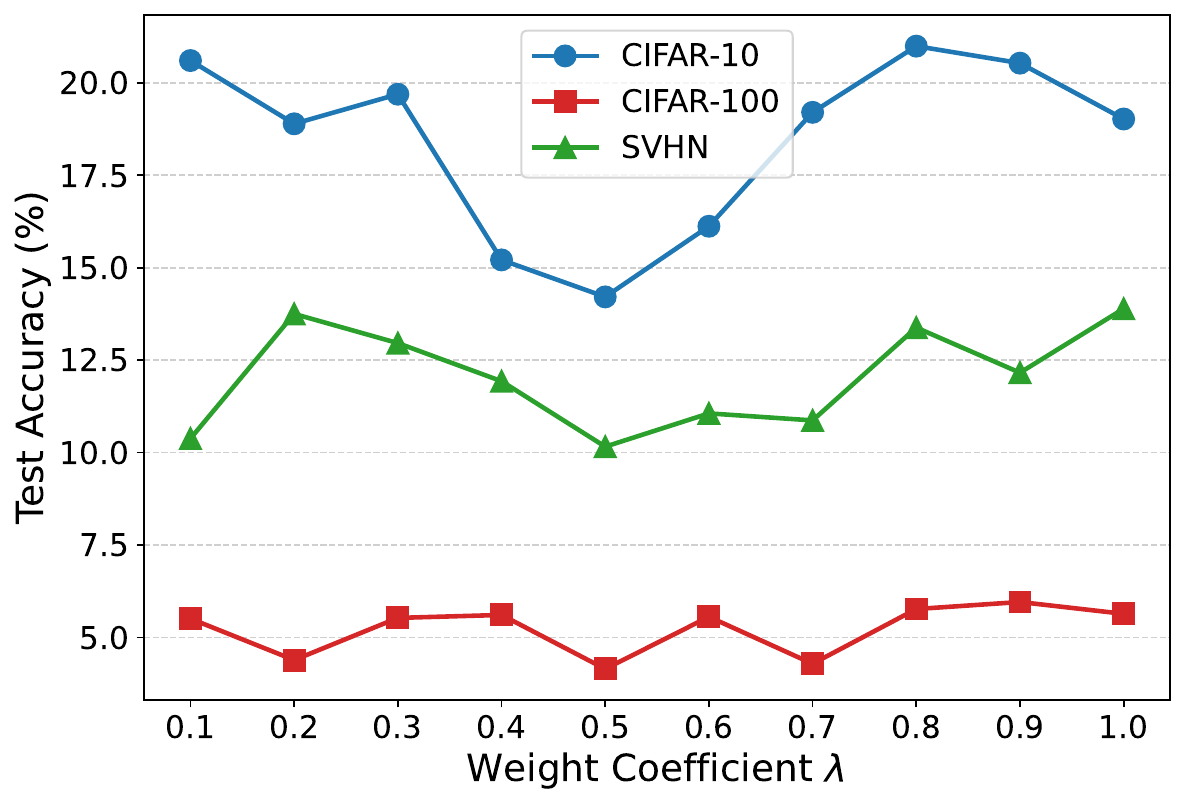}
    \caption{Effect of the weight coefficient $\lambda$ on CIFAR-10, CIFAR-100, and SVHN.}
    \label{lambda_sensitivity}
\end{figure}
We investigate the role of the weight coefficient $\lambda$ in Eq.~\ref{overall_objective}, which balances the diversity loss against the shifting loss and the cross-entropy loss. Figure~\ref{lambda_sensitivity} reports the clean test accuracy on CIFAR-10, CIFAR-100, and SVHN as $\lambda$ varies from 0.1 to 1.0 on ResNet-18. Across the entire range, the accuracy fluctuates within a narrow band on all three datasets, demonstrating that our method is relatively insensitive to the selection of $\lambda$. We thus set $\lambda$ to 0.5 as the default in all experiments.

\subsection{Impact of Perturbation Budget}\label{Impact of Perturbation Budget}
\begin{table}[ht]
    \centering
    \setlength{\tabcolsep}{6pt}
    \vspace{-1em}
    \caption{Impact of the perturbation budget.}
    \label{tab:perturbation_budget}
    \vspace{1em}
    \begin{tabular}{cccccc}
        \toprule
        Dataset & Method & $2/255$ & $4/255$ & $8/255$ & $16/255$ \\
        \midrule
        \multirow{2}{*}{CIFAR-10} & EMN
        & 77.19 & 50.64 & 44.54 & 30.37 \\
        & \textbf{Ours}
        & \textbf{17.33} & \textbf{16.14}
        & \textbf{13.21} & \textbf{13.10} \\
        \midrule
        \multirow{2}{*}{CIFAR-100} & EMN
        & 56.45 & 42.15 & 18.86 & 15.51 \\
        & \textbf{Ours}
        & \textbf{32.73} & \textbf{10.30}
        & \textbf{3.21} & \textbf{2.94} \\
        \bottomrule
    \end{tabular}
\end{table}
We examine the impact of perturbation magnitude by varying the $\ell_\infty$ budget from $2/255$ to $16/255$ on CIFAR-10 and CIFAR-100. As shown in Table~\ref{tab:perturbation_budget}, DIVERT consistently achieves lower clean-test accuracy than EMN at every tested budget on both datasets. We observe that increasing the perturbation budget generally strengthens protection. For example, on CIFAR-100, DIVERT reduces clean-test accuracy from 32.73\% at $2/255$ to 3.21\% at the default budget of $8/255$, while further increasing the budget to $16/255$ yields 2.94\%. Similarly, on CIFAR-10, increasing the budget also enhances the unlearnability.

\subsection{Complete JPEG Defense}\label{more jpeg defenses}
\begin{table}[t!]
  \centering
  \caption{Test accuracy (\%) $\downarrow$ comparison against JPEG compression defense under linear probing with an ImageNet-pretrained ResNet-18 on CIFAR-10.}
  \vspace{3pt}
\begin{tabular}{cccccccccc}
            \toprule
            JPEG Compression  & 90 & 80 & 70 & 60 & 50 & 40 & 30 & 20 & 10 \\
            \midrule
            Clean  & 73.17 & 68.75 & 65.79 &63.67  &  62.08&60.53  & 57.95 & 54.52 &48.71  \\
            EMN    & 31.75 & 36.47 & 34.51 & 32.79 &32.32  & 37.05 & 33.98 & 26.46 & 21.44 \\
            TUE    &56.66  & 53.27 & 48.40 & 43.48 & 39.05 &34.84  &26.51 &21.85  &18.15  \\
            REM    &59.47  &52.08  & 57.58 & 52.77 & 47.21 & 41.17 & 32.24 &26.18  &22.07  \\
            LSP    &58.78  &50.03  & 40.74 &  37.04&  32.17& 26.60 & 23.71 &20.88  &20.72  \\
            VTG    &69.18  & 65.12 & 60.46 &54.51  &49.72  &  41.68& 32.19 & 25.13 & 21.32 \\
            \textbf{Ours}   & \textbf{24.07} & \textbf{26.39} &\textbf{25.58}  & \textbf{24.53} & \textbf{23.15} & \textbf{22.13} & \textbf{21.99} & \textbf{19.04} &\textbf{17.83}  \\
            \bottomrule
        \end{tabular}
    \label{complete_defense_jpeg}
\end{table}
We present the comprehensive evaluation of JPEG compression defenses under the linear probing protocol, as shown in Table~\ref{complete_defense_jpeg}. We observe a consistent decline in test accuracy across all models on both clean and different UE-protected datasets, as JPEG compression becomes more aggressive (quality decreasing from 90 to 10). This trend contrasts with prior findings in fully trainable settings~\citep{ISS_jpeg}, where stronger compression typically breaks unlearnable perturbations and subsequently restores test accuracy. We attribute this discrepancy to the inherent constraints of the linear probing paradigm. While aggressive compression continually undermines the crafted perturbations, it simultaneously corrupts the underlying semantic features of the images. Since the pretrained backbone remains frozen during linear probing, it cannot adapt to the new compressed images. For instance, the test accuracy on the clean baseline drops substantially from 73.17\% to 48.71\% as the JPEG quality decreases from 90 to 10. Consequently, the model is forced to rely on the degraded representations, which inherently bottlenecks the clean test accuracy and nullifies the potential gains from the removal of perturbations. 

\section{More Analyses}\label{More Analyses}
\subsection{Performance Gap between CNN and ViT}\label{Performance Gap between CNN and ViT}

\begin{table}[h]
    \centering
    \setlength{\tabcolsep}{12pt}
    \vspace{-1em}
    \caption{Fisher Discriminant Ratio (FDR) across different pretrained backbones.}
    \label{tab:cnn_vit_geometry}
    \vspace{1em}
    \begin{tabular}{cc}
        \toprule
        Pretrained Backbone & FDR \\
        \midrule
        ResNet-18 & 0.158 \\
        ResNet-50 & 0.173 \\
        VGG-11 & 0.160 \\
        DenseNet-121 & 0.173 \\
        \midrule
        ViT & \textbf{0.239} \\
        \bottomrule
    \end{tabular}
\end{table}

ViT generally exhibits better resistance to the perturbations, which results in relatively higher test accuracy, as shown in Table~\ref{main results}. To investigate the underlying mechanism, we analyze the class separability of clean features extracted by different pretrained backbones. Specifically, using the global and class-specific feature prototypes, we compute the inter-class
scatter $S_{\mathrm{inter}}$ and intra-class scatter $S_{\mathrm{intra}}$, which measure the dispersion of class prototypes around the global prototype and the dispersion of samples around their respective class prototypes, respectively. We then calculate the Fisher Discriminant Ratio (FDR) as
$
    \mathrm{FDR}
    = S_{\mathrm{inter}}/S_{\mathrm{intra}},
$
where a higher FDR indicates greater inter-class separation relative to within-class dispersion.

As shown in Table~\ref{tab:cnn_vit_geometry}, ViT exhibits a higher FDR compared with CNNs, which indicates stronger relative class separation in the evaluated ViT feature space. Under the same perturbation budget, such geometry may make it more difficult for perturbation-induced cues to dominate the clean semantic information and divert the decision boundary learned by the linear head. This observation offers an empirical explanation for the reduced protection effectiveness on ViT.

\subsection{Mechanism of Cross-Architecture Transferability}\label{Mechanism of Cross-Architecture Transferability}

\begin{table}[h]
    \centering
    \setlength{\tabcolsep}{10pt}
    \vspace{-1em}
    \caption{Spearman correlation of inter-class prototype geometry
    compared with the pretrained ResNet-18 surrogate on CIFAR-10.}
    \label{tab:cross_architecture_geometry}
    \vspace{1em}
    \begin{tabular}{cc}
        \toprule
        Target Backbone & Geometry Similarity \\
        \midrule
        ResNet-18 (random initialization) & 0.53 \\
        \midrule
        ResNet-50 & 0.98 \\
        VGG-11 & 0.97 \\
        DenseNet-121 & 0.95 \\
        GoogLeNet & 0.98 \\
        ViT & 0.91 \\
        \bottomrule
    \end{tabular}
\end{table}

The cross-architecture experiments in Table~\ref{cross-architecture} demonstrate strong generalizability of the generated unlearnable perturbations. Inspired by the claim that although pretrained backbones differ in architecture, they tend to preserve similar relational geometry for the same downstream data~\citep{pmlr-v235-huh24a,fumero2024latent}, we conduct experiments to investigate the geometric basis of cross-architecture transferability. Specifically, we compare their inter-class prototype geometry on CIFAR-10 using Spearman rank correlation, taking the pretrained ResNet-18 surrogate as the reference. This comparison measures the consistency in relative class-prototype relationships across feature spaces. For better comparison, we also include a randomly initialized ResNet-18 as a baseline.

As shown in Table~\ref{tab:cross_architecture_geometry}, the pretrained target backbones exhibit high geometry similarity with the surrogate, with correlations ranging from 0.91 to 0.98. In comparison, the randomly initialized ResNet-18 achieves a correlation of only 0.53. These results indicate that pretrained backbones share a similar semantic geometry of classes despite their architectural differences. Since DIVERT constructs synthetic anchors with reference to
class-prototype geometry, this shared semantic structure offers a plausible explanation for the observed transfer of protection beyond the surrogate backbone. 

\section{Computational Cost}\label{Computational Cost}
We evaluate the computational cost of DIVERT in terms of runtime, GPU usage, optimization convergence, and scaling. All experiments are conducted on a single NVIDIA
L40S GPU.
\begin{table}[h]
    \centering
    \setlength{\tabcolsep}{6pt}
    \vspace{-1em}
    \caption{Perturbation optimization cost on CIFAR-10 using ResNet-18 with a batch
    size of 64.}
    \label{tab:computational_cost}
    \vspace{1em}
    \begin{tabular}{ccccc}
        \toprule
        Method
        & GPU Memory (GB)
        & Time (s\,/\,epoch)
        & Total Time (s)
        & Test Accuracy (\%) \\
        \midrule
        EMN & 6.11 & 32.24 & \textbf{515.93} & 44.54 \\
        VTG & 29.90 & 678.14 & 20344.17 & 70.82 \\
        \textbf{Ours} & \textbf{3.46} & \textbf{20.22}
        & 1249.56 & \textbf{13.21} \\
        \bottomrule
    \end{tabular}
\end{table}

\textbf{Runtime and GPU Usage.}\label{Runtime and GPU Usage}
As shown in Table~\ref{tab:computational_cost}, DIVERT uses
less GPU memory and requires less time per epoch than EMN. Compared with VTG, DIVERT reduces both memory usage and total runtime. It also achieves the lowest clean test accuracy among the compared methods, demonstrating stronger protection.

\begin{table}[ht]
    \centering
    \setlength{\tabcolsep}{10pt}
    \vspace{-1em}
    \caption{Loss values during the two-stage optimization
    on CIFAR-10 with ResNet-18.}
    \label{tab:convergence}
    \vspace{1em}
    \begin{tabular}{cccccc}
        \toprule
        Epoch & 1 & 15 & 30 & 45 & 60 \\
        \midrule
        $\mathcal{L}_{\mathrm{shift}}$
        & 0.370 & 0.189 & 0.142 & 0.114 & 0.095 \\
        $\mathcal{L}_{\mathrm{div}}$
        & 0.214 & 0.023 & 0.020 & 0.025 & 0.024 \\
        $\mathcal{L}_{\mathrm{CE}}$
        & -- & -- & 3.134 & 0.066 & 0.029 \\
        \bottomrule
    \end{tabular}
\end{table}

\textbf{Optimization Convergence.}\label{Convergence}
Table~\ref{tab:convergence} summarizes the loss trajectories
during perturbation optimization.
$\mathcal{L}_{\mathrm{shift}}$ decreases steadily, while
$\mathcal{L}_{\mathrm{div}}$ drops early and subsequently
remains low with minor fluctuations.
The classification loss $\mathcal{L}_{\mathrm{CE}}$ is introduced
only in the second stage, during which it also decreases
substantially. These trends indicate stable optimization
across the two stages in the evaluated setting.

\begin{table}[ht]
    \centering
    \setlength{\tabcolsep}{12pt}
    \vspace{-1em}
    \caption{Perturbation generation cost on Tiny-ImageNet
    subsets of varying sizes using ResNet-18.}
    \label{tab:dataset_scaling}
    \vspace{1em}
    \begin{tabular}{ccc}
        \toprule
        Training Set Size & Time (s\,/\,epoch) & Total Time (s) \\
        \midrule
        10,000 (10\%)   & 5.45  & 382.52 \\
        25,000 (25\%)   & 12.04 & 784.52 \\
        50,000 (50\%)   & 23.02 & 1459.84 \\
        75,000 (75\%)   & 33.50 & 2081.75 \\
        100,000 (100\%) & 44.68 & 2759.24 \\
        \bottomrule
    \end{tabular}
\end{table}
\textbf{Scaling with Dataset Size.}\label{Scaling with Dataset Size}
We evaluate scalability by varying the number of training
samples on Tiny-ImageNet.
As shown in Table~\ref{tab:dataset_scaling}, both per-epoch
and total runtime grow approximately linearly with dataset
size, indicating predictable computational scaling across
the evaluated subsets.

\section{More Visualizations of Perturbed Images}\label{More Visualizations on UEs}
\begin{figure}[t]
    \centering
    \includegraphics[width=\textwidth]{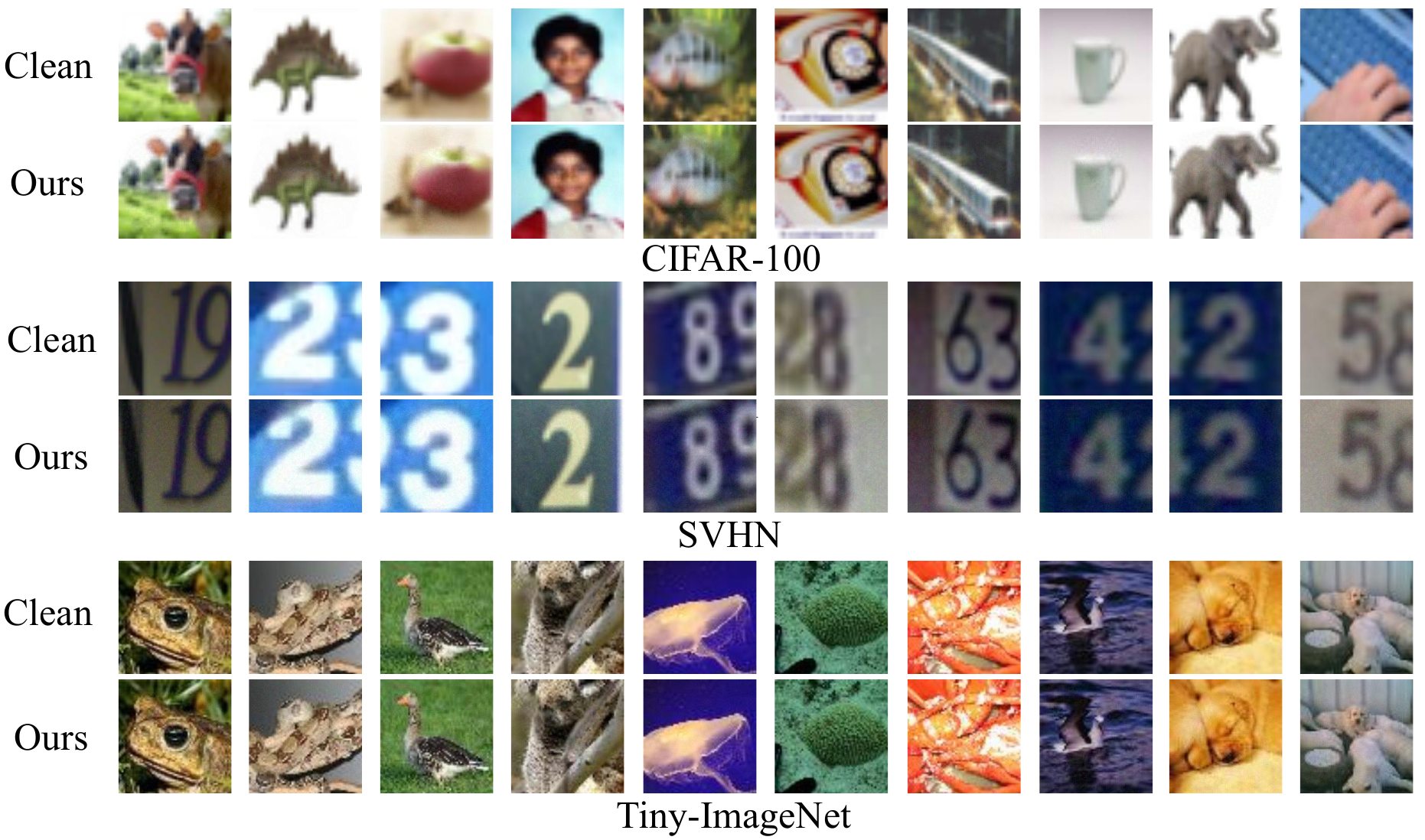}
    \caption{More visualizations of the perturbed images constructed by our method.}
    \label{more visualizations}
\end{figure}

To further demonstrate the imperceptibility of the crafted perturbations, we provide additional visualizations on CIFAR-100, SVHN, and Tiny-ImageNet, as illustrated in Figure~\ref{more visualizations}. We observe that the perturbations remain visually unnoticeable across all datasets and do not impact the perceptual quality. These results further confirm that the generated perturbations maintain imperceptibility to human eyes while still effectively enforcing unlearnability against linear probing.

\section{Discussion on Potential Implications}\label{Discussion on Potential Implications}
DIVERT induces unlearnability by establishing spurious separability in a semantic-decoupled subspace and diverting the decision boundary. These design choices suggest two broader implications.

\textbf{A New Design Perspective for UEs.} Unlike UE methods that primarily aim to disrupt representation learning, DIVERT decomposes the pretrained feature space into a class-semantic subspace and its orthogonal complement, then deliberately establishes spurious class-wise separability. This highlights an alternative direction for UE design: even when a pretrained backbone is frozen and its clean features remain discriminative, protection can be achieved by diverting the decision boundaries learned by the downstream classifier.

\textbf{Insight to Other Frozen-backbone Adaptation Paradigms.} Beyond linear probing, many practical adaptation pipelines freeze a pretrained backbone and train only lightweight modules, such as classification heads, adapters, or multimodal connectors~\citep{li2024eagle,zhang2024modality,zhang2026cofactgvr}. In these settings, protection strategies that rely on disrupting backbone learning may have limited effectiveness. The boundary-diversion principle may therefore guide the design of data-protection or watermarking methods that target downstream decision geometry, offering a potential direction for future research.

\section{Potential Societal Impact}\label{Broader Impacts}
This work adheres to the NeurIPS Code of Ethics. Our research investigates unlearnable examples as a data protection mechanism, with the goal of safeguarding individuals' data against unauthorized exploitation by machine learning systems. All experiments are conducted on publicly available datasets in compliance with their respective licenses, and our study involves neither human subjects nor sensitive personal data. Although techniques such as DIVERT could potentially be repurposed for adversarial ends, we underscore that the motivation behind this work is to advance privacy-preserving machine learning and strengthen defenses against unauthorized model training. We disclose our methodology and findings transparently to promote reproducibility and encourage responsible use within the research community.


\newpage

\end{document}